\documentclass[11pt]{article}

\usepackage[final]{acl}

\usepackage{times}
\usepackage{latexsym}
\usepackage[T1]{fontenc}
\usepackage[utf8]{inputenc}
\usepackage{microtype}
\usepackage{graphicx}
\usepackage{booktabs}
\usepackage{amsmath}
\usepackage{float}
\usepackage{caption} %

\newif\ifcomments
\commentsfalse

\newcommand{\dries}[1]{}

\IfFileExists{CJKutf8.sty}{\usepackage{CJKutf8}}{}
\newcommand{\david}[1]{}

\title{Code-Switching Ability Emerges From Bilingual Pre-Training}

\author{%
  \textbf{Dries Rooryck}$^{1,2}$, \ \textbf{Sara Kangaslahti}$^{1}$, \ \textbf{Nihal V. Nayak}$^{1}$ \\[2pt]
  \textbf{Wilka Carvalho}$^{1,2}$, \ \textbf{David Alvarez-Melis}$^{1,2}$ \\[2pt]
  $^1$Harvard University \quad $^2$Kempner Institute \\[2pt]
  \texttt{drooryck10@gmail.com}}

\usepackage{etoolbox}
\apptocmd{\thebibliography}{\interlinepenalty=10000}{}{} %
\begin{document}
\maketitle

\begin{abstract}
Bilingual speakers routinely code-switch, alternating between languages within one utterance.
Multilingual language models also display the ability to code-switch, despite mixed-language text making up a tiny fraction of their pre-training distribution. 
How code-switching comes about in language models is not well understood.
In this paper, we present the first controlled study of how code-switching emerges in language models during bilingual pre-training.
We pre-train English-German bilingual language models on controlled corpora without mixed-language documents,
and show that these models can code-switch coherently in outputs and 
outperform smaller models trained only on code-switched text.
We characterize this surprising form of compositional generalization with respect to model size, dataset size, and language imbalance.
We find that code-switching performance plateaus more rapidly with more data than with larger model size.
Furthermore, more data in a given language consistently improves the performance when switching \textit{into} that language and has language-dependent effects on switching \textit{out} of that language.
We finally compare bilingual training to introducing code-switched data, which moderately improves modeling ability while allowing models to distinguish human-acceptable code-switching from ablated versions.
Overall, these findings provide a comprehensive understanding of how code-switching is learned in language models.\footnote{We release our research code and data at \url{https://github.com/dcml-lab/emergent_cs_code}.}
\end{abstract}

\section{Introduction}
\label{sec:introduction}

Multilingual speakers often code-switch, or alternate between languages within one utterance \citep{poplack-1980-sometimes}.
Despite mixed-language documents making up a tiny portion of the pre-training mixture \citep{shao-etal-2026-role}, large language models (LLMs) often show the ability to produce coherent code-switched sentences~\citep{kuwanto-etal-2026-linguistics}. 
Producing well-formed code-switched sentences requires combining knowledge of two languages in a way the training distribution barely exhibits, making code-switching a compelling setting for studying how capabilities can emerge by composing separately learned skills.
In this work, we ask whether LLMs can learn to code-switch without training on code-switched text: does code-switching emerge when training with only monolingual corpora of two languages?

Prior work provides only a limited understanding of how language models learn to code-switch.
\citet{pires-etal-2019-multilingual,chuang2020trainingcodeswitchinglanguagemodel} show that multilingual training can transfer to code-switched inputs, but only by fine-tuning on the downstream task or using explicit code-switching losses.
More recently, multilingual models show inconsistent performance on code-switched tasks in LLM benchmarks~\citep{zhang-etal-2023-multilingual, yang-chai-2025-codemixbench, mohamed2025lostmixevaluatingllm}.
However, as these models are pre-trained on web-scale corpora with mixed-language text, they do not provide a controlled setup to evaluate code-switching ability, which is critical for assessing emergent abilities~\citep{wei-etal-2022-emergent,schaeffer-etal-2023-emergent,zhao2026random}.

In this work, we systematically study how English-German code-switching capability emerges \textit{without explicitly training on mixed-language data}.
To do so, we first introduce \textit{Switch BPB}, a perplexity-based metric for measuring code-switching performance (Section \ref{sec:measuring}).
We then train a set of models that extensively sweep over the model size and the training data proportion of monolingual English and German, as well as the fraction of code-switching data in the training corpus. 
We answer three main research questions:

\paragraph{RQ1:} \textbf{Can bilingual language models trained without mixed-language data learn to code-switch?}

\noindent We show that code-switching ability can emerge in LLMs by training only on monolingual corpora (Section \ref{sec:p0}).

 \paragraph{RQ2:} \textbf{How do scale and language exposure shape the development of code-switching ability?}\looseness=-1

\noindent We train many models, fit a scaling law for code-switching ability, and find that without mixed-language training data, code-switching ability plateaus more rapidly with the amount of bilingual data compared to model size (Section \ref{sec:p1}). 
Furthermore, adding more tokens in a given language reliably improves the model's performance of switching \textit{into} that language and has language-dependent effects on switching \textit{out} of it into the other language (Section \ref{sec:p2}).\looseness=-1

\paragraph{RQ3:}\textbf{How do the code-switching capabilities of bilingual models trained with and without mixed-language data compare?}

\noindent We demonstrate that while mixed-language data further improves code-switching performance, increasing model size can compensate for a lower amount of available mixed-language training data.
However, pure scale cannot compensate for code-switched data in teaching models to discriminate human-acceptable code-switching from ablated versions (Section \ref{sec:p3}).\looseness=-1

\section{Related Work}
\label{sec:related}

\paragraph{Emergent abilities.}
The term ``emergent abilities'' has come to refer to a variety of abilities that deep neural networks display with scale.
One direction of research on emergent abilities asks which task competences appear abruptly with scale on a fixed training distribution, such as few-shot arithmetic or multi-step reasoning~\citep{wei-etal-2022-emergent},
A second group study abilities that emerge abruptly over training time, such as grokking and the phase change behind in-context learning~\citep{power-etal-2022-grokking, olsson-etal-2022-context}.
A third group study how abilities emerge from composition of training data despite receiving no direct supervision,
such as cross-lingual transfer from monolingual-only pretraining~\citep{pires-etal-2019-multilingual}, or conditional diffusion models composing concepts to generate OOD samples \citep{okawa-etal-2023-compositional}.
We study code-switching as emergent in the first and third sense: the ability seems to emerge when scaling model size and bilingual data despite having no mixed-language data in training.

\paragraph{Ability of LLMs to model code-switching.}
Code-switching has been studied in NLP for decades~\citep{winata-etal-2023-decades},
and a growing body of work evaluates it in LLMs~\citep{sheth-etal-2026-beyond}.
Studies benchmarking pre-trained LLMs show that multilingual LLMs underperform smaller
fine-tuned models~\citep{zhang-etal-2023-multilingual, winata-etal-2021-multilingual},
degrade on code-mixed task variants~\citep{yang-chai-2025-codemixbench}, and lose comprehension when foreign words are embedded in an English sentence~\citep{mohamed2025lostmixevaluatingllm}.
However, the models studied are trained on web crawls that contain mixed text \citep{shao-etal-2026-role, blevins-zettlemoyer-2022-language, briakou-etal-2023-searching}. We provide a 
controlled setup for understanding how code-switching ability scales with model size and training-data composition by pre-training bilingual models with mixed-language data removed.

\paragraph{Code-switched data in controlled pre-training setups.}
Prior work that adopts controlled experiments to study code-switching in LLMs asks whether code-switching in training improves translation ability
\citep{shao-etal-2026-role} or cross-lingual transfer and representation alignment \citep{yoo-etal-2025-code-switching, rooryck-etal-2026-feeding, wang-etal-2025-investigating, huang-etal-2026-introducing}.
Others analyze code-switching as an undesired side-effect of training reasoning language models \citep{li-etal-2025-impact, wang-etal-2025-language}.
We do not take a stance on the desirability of code-switching, we instead make code-switching ability itself the dependent variable and measure how competently models switch as we vary data composition and scale.

\paragraph{Code-switching without mixed-language data.}
Interest in cross-lingual structure dates back to the Bertology era of NLP, when it was established that 
word embeddings of different languages can be aligned without any parallel data
\citep{lample-etal-2018-word}, and that multilingual encoders trained on unpaired monolingual
corpora acquire cross-lingual representations \citep{conneau-lample-2019-cross}. 
Several earlier works explicitly aim to model code-switching without code-switched data.
However, these add extra objectives that encourage cross-lingual alignment, and study recurrent neural networks (RNNs) with output-embedding constraints \citep{chuang2020trainingcodeswitchinglanguagemodel} or bilingual attention language models (BALMs) on parallel data \citep{lee-li-2020-modeling}.
On the other hand, \citet{pires-etal-2019-multilingual} show that multilingual BERT fine-tuned on monolingual part-of-speech data transfers zero-shot to code-switched input.
This measures task transfer rather than the ability to model or generate code-switching itself.
We investigate what makes code-switching ability come about in transformer LLMs with standard next-token training.

\section{Measuring code-switching ability}
\label{sec:measuring}

In this section, we introduce Switch BPB, a language-agnostic evaluation metric that measures a model's ability to code-switch fluently.
We first provide background on code-switching and bits-per-byte (BPB).
Then, we motivate the need for a new metric by highlighting the limitations of BPB.
Finally, we show how Switch BPB addresses these issues.

\paragraph{Code-switching}

For our purposes, we define code-switching as the ability to use two or more languages within one context \citep{poplack-1980-sometimes}.
We use terminology from the Matrix Language-Frame (MLF) model of code-switching \citep{myers-scotton-1993-duelling}, where elements from an \textit{embedded} language are inserted into the morphosyntactic frame of a \textit{matrix} language.
We study code-switching as a phenomenon that occurs in multilingual language models, without assuming that it is inherently desirable or undesirable.

\paragraph{Bits-per-byte.}
Bits-per-byte (BPB) is a measure of how many bits of information the model needs to encode each byte of text~\citep{gao-etal-2020-pile}. It is the teacher-forced cross-entropy measured in the tokenizer's byte-pair tokens, normalized by the number of UTF-8 bytes of the underlying text.
More formally, given a sequence of tokens as $S=(t_1,\ldots,t_M)$, the next-token NLL in bits is $\ell_i = -\log_{2} p_\theta(t_{i+1} \mid t_{1:i})$.
Then, the BPB over a sequence $S$ is:

\begin{equation}\label{eq:bpb}
\mathrm{BPB}(S)=\frac{\sum_{i \in S} \ell_i}{b(S)}
\end{equation}
where $b(S)$ is the total UTF-8 byte length of $S$.

\paragraph{Motivation for our metric.}
Standard BPB is computed over all tokens in a corpus, which can be misleading for measuring code-switching ability.
In a code-switched corpus containing two languages, most tokens continue a monolingual context, whereas
only a subset of tokens are at positions relevant for modeling the switch.
In our gold Denglisch evaluation corpus, for example, switched words make up just $\sim 5 \% $ of the bytes.
Naively measuring the BPB over all tokens thus underreports the difficulty of code-switching.
\looseness=-1 Prior work recognizes this: \citet{pratapa-etal-2018-language} and
\citet{winata-etal-2019-code} report perplexity restricted to switch points alongside corpus perplexity, and \citet{lee-li-2020-modeling} 
evaluate word perplexity only at switch points because switches are a minority of positions. Relatedly, switch-point surprisal predicts where humans code-switch~\citep{calvillo-etal-2020-surprisal}.

\paragraph{Switch BPB.}
To address this limitation of standard BPB for measuring code-switching ability, we introduce Switch BPB.
To calculate Switch BPB, we first find all switch-words in a code-switching corpus, which we define as all first words after a switch of language.
Then, we simply add up all the bits from the tokens spanning these switch words, and divide by the bytes needed to represent that text.
Formally, Switch BPB is Equation~\eqref{eq:bpb} evaluated on the switch words only:
$\mathrm{SwitchBPB} = \mathrm{BPB}(S_{\mathcal{W}})$, where $S_{\mathcal{W}}$ is the subsequence of tokens spanning the switch words $\mathcal{W}$ and $b(S_{\mathcal{W}})$ counts only those words' bytes.
The token losses $\ell_i$ are computed with the preceding context.
Consider this example of a code-switched sentence from the TongueSwitcher corpus~\citep{sterner-teufel-2023-tongueswitcher}:
\begin{quote}
\dots entweder blaue
\textbf{\textcolor{red}{[\textvisiblespace bag][gy]}}
jeans \textbf{\textcolor{blue}{[oder]}} schwarze \dots
\end{quote}
\begin{quote}
(\emph{Translation: \dots either blue baggy jeans or black \dots})
\end{quote}

where \textbf{\textcolor{red}{baggy}} is the English switch word and \textbf{\textcolor{blue}{oder}} is the switch word back to German.
The word \emph{jeans} continues the English span but is not the first word after the switch.
Switch BPB also reports two directional metrics: Switch BPB$_{De\rightarrow En}$ is the BPB of the switch words from German to English (here \emph{baggy}), and Switch BPB$_{En\rightarrow De}$ is the BPB of the switch words from English to German (here \emph{oder}).
Reporting the directions separately follows \citet{winata-etal-2019-code}, who observe strong directional asymmetries in perplexity.

Relative to \citet{lee-li-2020-modeling}, we use human-annotated word tags rather than a script heuristic (necessary for a same-script pair like German--English),
we score all the tokens of the switched word's BPE span in bits-per-byte rather than word perplexity, and we report each direction separately.

\textbf{Alternative metrics.}
One could also score the singular token after a switch, which is
a more point-wise measurement which we find to be nearly identical to Switch BPB (Appendix~\ref{app:span-point}).
Or one could score all words after a switch until the next switch.
However, this would average over different lengths of switched runs in different parts of the corpus, which is less interpretable.
We use Switch BPB because it is robust to tokenizer segmentation and is simple to understand.

\section{Experimental Setup}
\label{sec:setup}

\subsection{Monolingual corpus creation}
\label{sec:data}
We find that MonoWeb~\citep{shao-etal-2026-role}, the closest analogue in the literature to a multilingual corpus that aims to remove mixed-language documents at scale, has a small but non-negligible amount of other-language and mixed text (Appendix~\ref{app:monoweb}).
To further ensure the monolinguality of our corpora, so that any emergent code-switching we see is not due to residual mixed-language documents,
we start from FineWeb English~\citep{penedo-etal-2024-fineweb} and FineWeb-2 German~\citep{penedo-etal-2025-fineweb2}.
We then segment each document into sentences with NLTK Punkt~\citep{kiss-strunk-2006-unsupervised}, and classify every sentence with the fastText \texttt{lid.176} language identifier~\citep{joulin-etal-2017-bag}.
If any sentence is labeled as the other language of the pair, we discard the entire document.
This keeps 92.9 \% of German documents and 98.6 \% of English documents, leaving 45B and 140B monolingual tokens in English and German, respectively.
We quantify residual anglicisms and loanwords, which are a natural result of language contact~\citep{onysko-2007-anglicisms}, in Appendix~\ref{app:details-rq3}.

\subsection{Code-switching evaluations}\label{sec:code-switching-evaluations}
We use two corpora of naturally occurring German--English code-switching from social media:
TongueSwitcher (TS)~\citep{sterner-teufel-2023-tongueswitcher} and Denglisch~\citep{osmelak-wintner-2023-denglisch}.

\begin{figure*}[t]
  \centering
  \includegraphics[width=\textwidth]{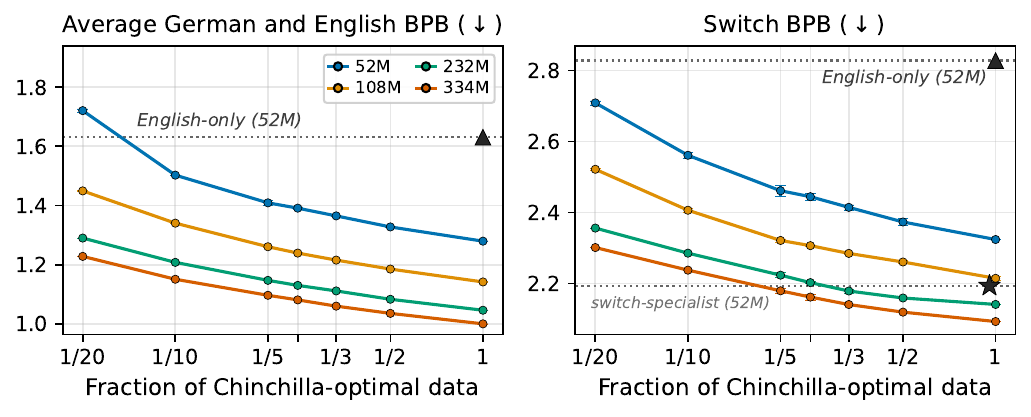}
  \caption{
\textbf{Code-switching ability emerges without mixed-language data.}
Switch BPB (right) and Monolingual BPB (left, averaged over the two languages) both fall steadily with
model size and data for 50/50 English--German trained models (colored dots).
From 232M parameters on, bilingual models outperform a 52M specialist trained only on TongueSwitcher (star, TS-only) on Switch BPB.
A 99.9\%-English model (triangle) is worse than every bilingual model at switching.
  }
  \label{fig:p0}
\end{figure*}
\begin{table*}[t]
  \centering\small
  \begin{tabular}{p{0.13\textwidth} p{0.37\textwidth} p{0.42\textwidth}}
  \toprule
  Model & Input (TongueSwitcher prefix) & Model output (switched spans in \textcolor{red}{red}) \\
  \midrule
  108M &
  Ich dachte das wäre ein Scherz, bis ich mir das Profil angesehen habe ... You cannot &
  \textcolor{red}{\emph{see my profile until you check it out''}} Dann habe ich die Möglichkeit, den Beitrag zu kommentieren. \\
  \addlinespace
  232M &
  ich habe boog videos zu machen, ich habe jetzt struktures in videos &
  , die zeigen wieviel ich habe und ich habe ein paar pointen, aber ich habe nicht das nötige \textcolor{red}{\emph{information about how to get rid of duplicate videos}}, aber ich habe eine frage an dich, ob du es trotzdem tun kannst. \\
  \addlinespace
  511M&
  When little violets pop up on my lawn in May I always think of this German song Man schafft &
  es nicht, weil er so \textcolor{red}{\emph{ingenious and inventive is, but I'm sure it's a little too clever to be funny.}} \\
  \bottomrule
  \end{tabular}
  \caption{\textbf{Despite having seen no code-switched training data, bilingual models produce all kinds of German--English code-switching when prompted with mixed-language
  inputs.}
  Each row shows a TongueSwitcher tweet prefix (left) and a 48-token continuation
  (right) from a model trained on 2.74B tokens of 50/50 monolingual English--German.
  \textcolor{red}{\emph{red italics}} mark switched spans of words in the continuation.
  Completions are sampled at temperature 0.6.
  Examples are cherry-picked for readability. See Appendix~\ref{app:generations} for a systematic analysis.
  }
  \label{tab:gen-examples}
  \label{table:gen}
\end{table*}

Both corpora provide word-level language tags (German D, English E, intra-word mixed M; Denglisch also marks shared and language-independent tokens).
TongueSwitcher is a much larger tweet corpus that mostly uses German as the matrix language with English insertions, whereas Denglisch is smaller and more language-balanced (see Table~\ref{tab:cs-corpora}).
We use TongueSwitcher as the code-switched training corpus and Denglisch as the evaluation corpus.
This allows us to evaluate 52M-parameter code-switching-only models at Chinchilla scale~\citep{hoffmann-etal-2022-training},
on an out-of-domain code-switching corpus,
ensuring that we do not conflate code-switching competence with better
fluency of a register or style (Table~\ref{tab:cs-corpora}).
In Section~\ref{sec:p3} we employ the ACS benchmark~\citep{sterner-teufel-2025-minimal} to test whether our models prefer human-acceptable switches.
Since ACS is built from TongueSwitcher tweets, we scan its 10{,}433 German--English pairs against TongueSwitcher and find the sentence of 7{,}397 pairs (70.9\%) contained verbatim in a tweet.
We remove the 7{,}674 matching tweets from the training pool entirely and evaluate only on these 7{,}397 ACS pairs to ensure that no model is ever trained on a sentence it is evaluated on.

\subsection{Models and Training}
\label{sec:models}
We train GPT-2 decoder-only models ~\citep{radford-etal-2019-language} and change model width and depth to vary the number of parameters (N) from 11M to 817M parameters.
We use a single byte-pair encoding tokenizer across all experiments with a vocabulary size of 30k. This tokenizer is trained on a mixture of
English, German, TongueSwitcher (400M characters each) and all 27M characters of Denglisch.
See Appendix~\ref{app:tokctrl} for evidence that tokenizer exposure to
code-switched text does not affect our results, which allows us to compare all models
straightforwardly.
For hyperparameter details see Appendix~\ref{app:training}.
We train these models with varying number of total training tokens (D), split as English training tokens $D_{en},$ German training tokens $D_{de}$, and tokens from code-switched corpora $D_{cs}$. We write $f = D/20N$ for the fraction of the Chinchilla-optimal budget \citep{hoffmann-etal-2022-training}.

\label{sec:results}

\section{Can bilingual language models trained without mixed-language data learn to code-switch?}

\label{sec:p0}
To investigate the emergence of code-switching capability,
we must first determine to what extent code-switching ability can be learned solely from monolingual corpora. 
In this experiment, we show this using Switch BPB and model generations with code-switched prefixes.

\paragraph{Setup.} 
We pre-train bilingual models on an English-German data mixture where the number of tokens seen in English and German is equal ($D_{en}=D_{de}$) with no mixed-language documents.
Models trained vary in their token-to-parameter ratio (from $D=N$ to $D=20N$).
We compare these models to a code-switching specialist: a 52M-parameter model trained only on the ${\sim}1$B tokens of the code-switched TongueSwitcher corpus.
Full details in Appendix~\ref{app:details-rq1}.

\paragraph{Results.}
We find that models can code-switch without mixed language data.
Surprisingly, bilingual models (232M and 334M) with enough scale achieve lower Switch BPB than a smaller code-switching specialist model (Figure~\ref{fig:p0}).
Note that from Figure~\ref{fig:p0}, Switch BPB lags behind monolingual BPB, since models are more competent at continuing in one language as opposed to modeling a switch to the other language.
Consistent scaling with parameter count and training tokens still holds for both monolingual BPB and Switch BPB.
These results show that code-switching emerges through bilingual pre-training without explicitly training on code-switched documents.
We show that all our results also hold when training and evaluating on the English and German splits of
MonoWeb~\citep{shao-etal-2026-role} in Appendix~\ref{app:robustness}.

Table \ref{table:gen} shows temperature sampling from trained bilingual models of different sizes conditioned on code-switched prefixes.
Surprisingly, especially at larger model sizes (see \#2 in Table \ref{table:gen}), we observe that the model inserts tokens in the embedded language \citep{myers-scotton-1993-duelling}
and then switches back to the matrix language (the language the generation started in) without any explicit training for code-switching.
On some occasions, the model even produces intra-sentential switches of its own accord (see the second example in Table \ref{table:gen}).
Empirically, smaller model sizes (52M and 108M) produce less code-switching, though they are noisier in generation, more
often producing degenerate or incoherent outputs.
We give finely analyzed generation results in Appendix~\ref{app:generations}, where we look at the effect on output code-switching of factors such as the sampling temperature, the ``switchiness''
of the input, the model size, and the number of tokens trained on.

\begin{figure*}[t]
  \centering
  \includegraphics[width=\textwidth]{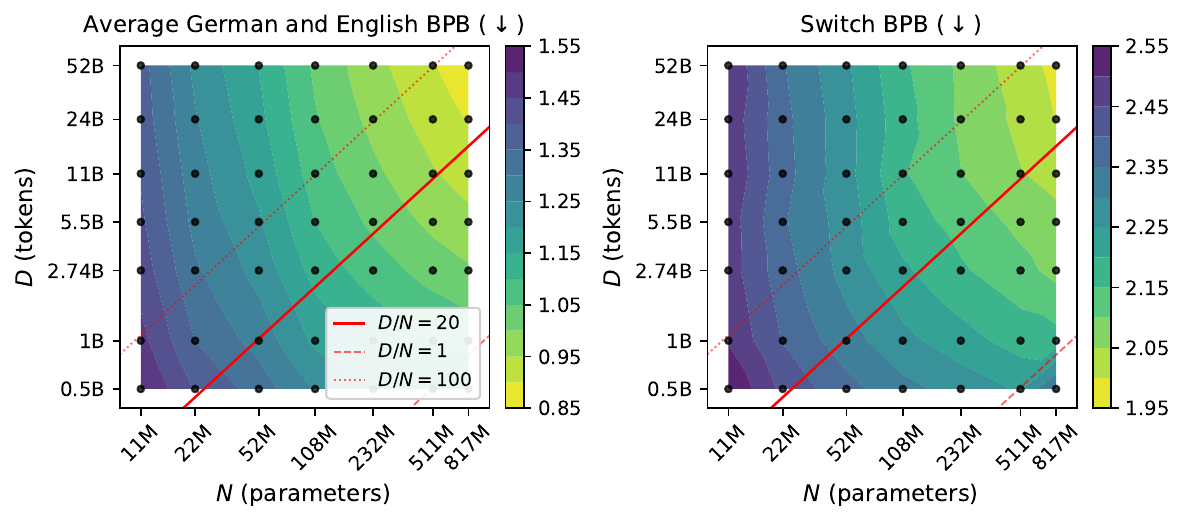}
  \caption{\textbf{Code-switching ability improves predictably with model size and
  monolingual data, despite training on zero code-switched text.}
  Every dot is a trained model in a sweep over data sizes 0.5B--52B and model sizes 11M--817M, trained on a
  50/50 English--German mix with no code-switched data.
  Shaded by average German and English BPB (left), Switch BPB on Denglisch (right).
  Red lines show slices with constant $D/N.$ 
  }
  \label{fig:p1}
\end{figure*}

\begin{table*}[t]
\centering\small
\begin{tabular}{lccccc}
\toprule
metric & $E$ & $\alpha$ (size) & $\beta$ (data) & ARE\,\% & RMSE($\log L$) \\
\midrule
Average German and English BPB & .50 & .233 [.17,.31] & .217 [.07,.37] & 1.2 & .014 \\
Switch BPB   & 1.73 & .224 [.14,.34] & .412 [.15,.83] & 1.0 & .010 \\
\bottomrule
\end{tabular}
\caption{\textbf{Switch BPB decays with model size at the same rate as monolingual
average BPB} ($\alpha \approx .22$). The data term decays twice as fast ($\beta = .41$
vs.\ $.22$) toward a higher irreducible floor ($E = 1.73$ vs.\ $.50$).
Power law fits on 46 models ($N$ = total parameters, 10.8M--817M; $D$ 0.5--52B).
Brackets indicate the bootstrap 95\% CIs from 300 resamples.
Seed-to-seed noise is roughly 0.001 BPB.
More granular breakdown in Table~\ref{tab:fits-ts} (Appendix~\ref{app:ts-fits}).}
\label{tab:fits}
\end{table*}

\begin{figure*}[t]
  \centering
  \includegraphics[width=\textwidth]{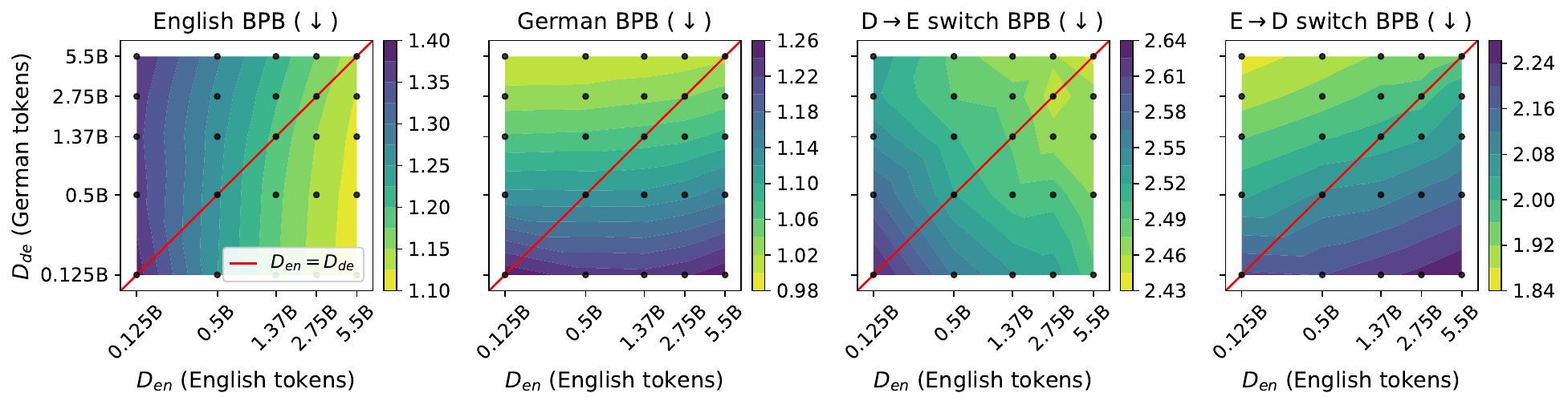}
  \caption{
  \textbf{Adding more tokens in one language improves the ability to switch into that language and has language-dependent effects on switching out of it into the other language.}
  Each panel is shaded by one loss metric on 108M-parameter models trained with independently varied amounts of English
  ($D_{en}$) and German ($D_{de}$) data. The red line marks balanced data.
  Monolingual BPB (panels 1--2) improves only with data from that language.
  E$\rightarrow$D switches (panel 4) are similar: more German data teaches the
  language being switched into, while more English data hurts when modeling a switch into German.
  D$\rightarrow$E switches (panel 3) are noisier, but improve with more English and with more German. 
  Seed-to-seed noise is around 0.006-0.021 BPB.
  }
  \label{fig:rq3}
\end{figure*}

\section{How do scale and language exposure shape the development of code-switching ability?}
After showing that code-switching emerges without mixed-language training, here we characterize the training conditions under which this emergent code-switching arises.
We study how code-switching ability changes with model size and amount of training data (Section \ref{sec:p1}).
We then vary training data composition to determine whether each language contributes symmetrically to switching performance (Section \ref{sec:p2}). 
\subsection{Scaling Laws in Model Size and Data}
\label{sec:p1}

\paragraph{Setup.} We train a grid of models with $D_{en}=D_{de}$ with model sizes from 11M to 817M parameters, and nested corpora from 0.5B to 52B tokens.
We fit a Chinchilla scaling law~\citep{hoffmann-etal-2022-training, finzi-etal-2025-compute, pearce-song-2024-reconciling} to the trained models'
held-out BPB on various targets $L(N,D)$: 
$$L(N,D) = E + A\,N^{-\alpha} + B\,D^{-\beta}$$

We restrict our fits to the regime $D/N_{ne} \geq 2$ where models are not drastically undertrained.
We follow \citet{besiroglu-etal-2024-chinchilla} and \citet{qin-etal-2026-bridging} for fitting procedure.
Namely, we minimize a Huber loss ($\delta = 10^{-2}$) on the residuals in log space, $\log \hat{L} - \log L$, with the amplitudes $A$ and $B$ parameterized on a log scale.
We quantify uncertainty in the fitted exponents with 95\% confidence intervals.
Following \citet{choshen-etal-2025-hitchhiker}, we measure the ability of our fits to extrapolate using ARE\%, the absolute relative error of held-out prediction.
This corresponds to how well a fit can extrapolate its prediction to the models of largest size (817M).
We also report RMSE($\log L$), the residual RMS in log space.
Full details in Appendix~\ref{app:details-rq2}.

\paragraph{Results.}
From Table~\ref{tab:fits} we see that average monolingual BPB falls
 at matched rates with more data and more parameters, consistent with Chinchilla scaling.
Switch BPB drops with model size like monolingual BPB ($\alpha \approx$ 0.22 vs 0.23).
However, the data-reducible component of switch BPB is small ($\leq 0.16$~BPB anywhere in our range) and decays
twice as fast per decade of data ($\beta=.412$ vs $.217$).
\looseness=-1 Thus, beyond a few billion tokens, additional monolingual data has a diminishing effect on reducing Switch BPB.
What remains is a large irreducible floor $E$. 
Even at our largest scale, the fitted floor still accounts for
86\% of Switch BPB (1.73 of 1.99 BPB), versus only 57\% for monolingual BPB.
This suggests that although monolingual data can improve switch BPB, reductions past a certain point start requiring significantly more tokens.
In Appendix~\ref{app:repetition} we show how in the data-scarce setting, additional epochs keep improving monolingual BPB while Switch BPB worsens past five epochs.
We provide the same fits and plots with accompanying analysis on TongueSwitcher in Appendix~\ref{app:ts-fits}.

\subsection{Effect of each language on code-switching ability}
\label{sec:p2}

\looseness=-1 In Section \ref{sec:p1} we varied $D$ and held $D_{en}=D_{de}.$
To decompose switching ability into the contributions of data in each language,
we vary $D_{en}$ and $D_{de}$ separately and measure BPB on each switch direction separately.

\paragraph{Setup.}
\looseness=-1 We hold model size fixed at 108M parameters and train models with $D_{en}$ and $D_{de}$ varying independently
from 0.125B to 5.5B tokens in a 5 by 5 grid.
We then analyze trends in the monolingual English and German BPB, and in the $E \rightarrow D$ and $D \rightarrow E$ switch BPB on the Denglisch corpus.
Full details in Appendix~\ref{app:details-rq3}.

\begin{figure*}[t]
  \centering
  \includegraphics[width=\textwidth]{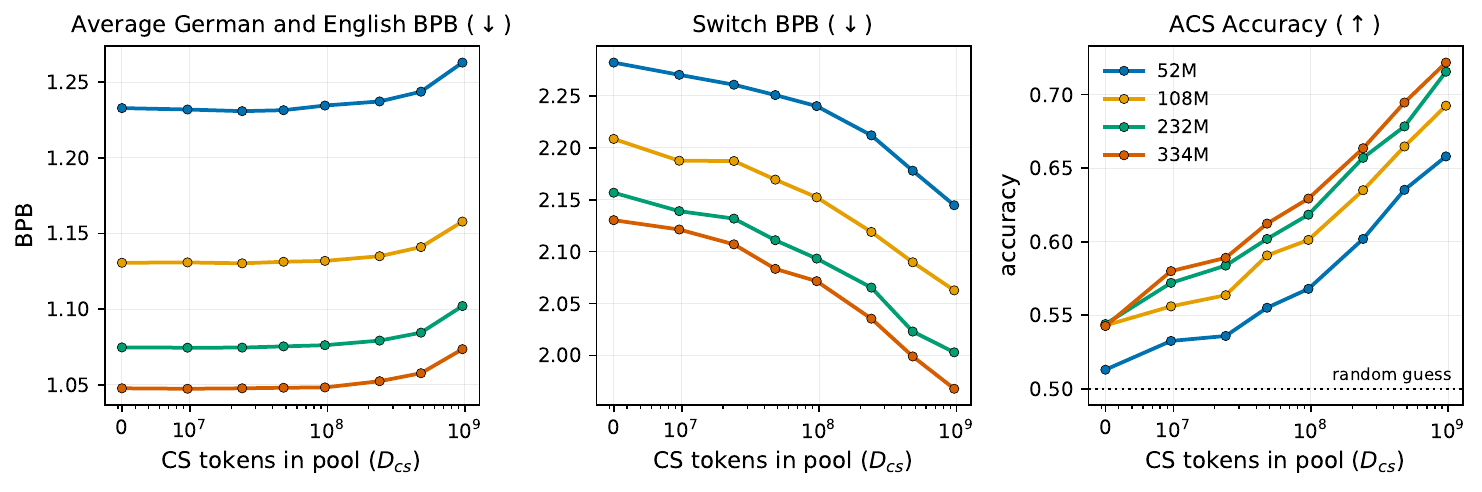}
  \caption{
    \textbf{At a fixed training budget, replacing 35.1\%  of monolingual tokens with
code-switched text improves switching about as much as a $4.5\times$ increase in model
size, at almost no cost to monolingual ability} (Panel 2).
Each curve replaces $D_{cs}$ monolingual tokens with TongueSwitcher text in a fixed
2.74B-token budget, holding per-language exposure balanced at $D_{en}=D_{de}$.
Leftmost point = bilingual model without code-switched training data.
Minimal-pair accuracy on a code-switching benchmark (right) rises from near chance to a competent range (dotted line).
    }
  \label{fig:dose_soloweb}
\end{figure*}

\paragraph{Results.}

From Figure~\ref{fig:rq3}, monolingual BPB falls with the number of tokens seen of
the measured language and rises slightly with tokens of the other language (Panels 1 and 2).
The same trend holds for $E \rightarrow D$ switches (Figure~\ref{fig:rq3}, 4th panel), where extra German tokens lower the BPB and extra English tokens raise the BPB for switching \textit{into} German.
However, $D\rightarrow E$ switches do not follow this pattern: the D$\rightarrow$E BPB roughly improves with both languages' data (Panel 3).
We provide details on one hypothesis for this -- that German contains more English borrowings than English does German ones -- in Appendix~\ref{app:details-rq3}.

\section{What does mixed-language data contribute to code-switching ability beyond monolingual data?}
Now that we have established that bilingual models without code-switched data can still learn to code-switch, and we have characterized this across
scale and language exposure, we compare the abilities of our bilingual models to models trained with code-switched data.

\label{sec:p3}
\paragraph{Setup.}

We train a grid of models across four sizes, where we keep the total data budget fixed but we vary the
proportion of tokens from a code-switched corpus we include.
We replace monolingual data by various budgets of tokens from TongueSwitcher, corresponding
to proportions of 0 \% to 35.1 \% of our data budget. Counting only tokens spanning the word after a switch,
we add up to $99.81M$ switch tokens.
Since the TongueSwitcher data we add is mostly German by word-tags (Table~\ref{tab:cs-corpora}),
we rebalance how much monolingual data we add from each language so that we end up with $D_{en} = D_{de}$ and $D=2.74$B.
We further evaluate whether models can distinguish human-acceptable code-switching with the ACS benchmark (\citealt{sterner-teufel-2025-minimal}; Section~\ref{sec:code-switching-evaluations}).
Full details in Appendix~\ref{app:details-rq4}.

\paragraph{Results.}
Figure~\ref{fig:dose_soloweb} gives us four clear takeaways.
First, we see that on a per-token basis, the effect of code-switching data in training on switch BPB is modest.
Including all ${\sim}$1B tokens of TongueSwitcher (out of 2.74B) lowers Denglisch switch BPB by $\approx0.14$ BPB at every model size,
which is about what a model size step from 52M to 232M with no code-switching gains (Panel 2).
In other words, at matched data, model scale can compensate for having a less mixed corpus (Panel 2). 
A 232M-parameter model trained on a tenth as much code-switching data ($\sim$100M tokens) can achieve lower switch BPB than a 52M-parameter model trained
with the full code-switched corpus.
Second, held-out monolingual BPB only changes minimally even when CS tokens make up 1B out of the 2.74B tokens in the pool.
This means that switching ability is gained without paying in monolingual ability (Panel 1) by adding switched data.

Third, code-switched data can push Switch BPB below the plateau that monolingual scaling reaches at fixed size.
In Figure~\ref{fig:p1}, a 52M model stays near 2.26 Switch BPB from 11B to 52B monolingual tokens;
with only $D{=}2.74$B total tokens and $0.96$B of them from TongueSwitcher ($\approx$35\%), the same size model reaches 2.145 BPB.

Finally, we can think of monolingual data as being sufficient to give models the ability to code-switch, while switched data helps models switch in a human-acceptable way (Panel 3).
The ACS benchmark results (Panel 3 of Figure~\ref{fig:dose_soloweb}) show that the improvement from extra code-switching data helps the model discriminate between human-acceptable and unacceptable code-switched sentences.
All the while, models trained only on monolingual data remain near-chance at ACS (Panel 3, ACS benchmark \citep{sterner-teufel-2025-minimal}).

\vspace{-0.15cm}
\section{Conclusion and Discussion}
\label{sec:conclusion}
\looseness=-1 In this work, we systematically study how code-switching ability can emerge through standard language model training on English and German separately, without code-switched data.
At sufficient scale, our bilingual models overtake smaller models trained entirely with code-switched data in terms of Switch BPB, the average BPB over words after a switch in a corpus of code-switched text.
This ability follows a scaling law where Switch BPB improves with model size and bilingual data. We note directional asymmetry as to how loss on switches into German vs. switches into English is reduced by data from either language.
We show how replacing the bilingual data with code-switched text at a fixed data budget slightly improves Switch BPB past what scaling monolingual data alone can do, 
and furthermore teaches the model what switches are human-acceptable.
Results in Appendix~\ref{app:zh} with models trained in Chinese and English show code-switching ability is learned less fluently, suggesting that
 token-sharing or script-sharing may be responsible for fluent interpolation across languages with minimal supervision.

\section*{Limitations}

We briefly discuss limitations and directions for future work.

\paragraph{Language breadth.} We trade off breadth of language-pairs covered for a controlled and detailed study of English--German code-switching.
Results in Appendix~\ref{app:zh} on Chinese--English suggest that code-switching is learned less well emergently for typologically and typographically distant languages.

\paragraph{Corpus monolinguality.} Borrowings and cognates from language contact mean that what we would regard as monolingual data can still retain words that are tokenized the same 
as a different-language word.

\paragraph{Metric scope.} Our metric, Switch BPB, measures prediction at switch points, which as a loss-based metric is interpretable and comparable across scale regimes,
but does not by itself imply the ability to code-switch in a way that would be deemed coherent by humans.

\paragraph{Model scope.} We look only at one architectural family (GPT-2) and evaluate on models between 11M and 817M parameters. The extent to which our findings generalize to other model sizes and families remains to be investigated.

\section*{Ethical Considerations}

Our paper studies code-switching in controlled LLM training setups. Code-switching is the everyday register of multilingual communities
whom NLP systems do not serve well. We hope our findings improve the community's understanding of language models' ability to code-switch,
though we leave to future work the transfer of our conclusions to code-switching involving lower-resourced languages.
All corpora and benchmarks used are public research releases used under their licenses.
No new human data was collected and no annotators were employed.

\paragraph{Use of AI assistants.} We used Claude Fable 5 to assist with literature review
and code for experiments and plotting. All outputs were thoroughly reviewed. All text is written by the authors.

\section*{Acknowledgments}
Many thanks to Alex Cai and Greta Tuckute for helpful discussions.
David Alvarez-Melis, Sara Kangaslahti, Nihal V. Nayak, Wilka Carvalho, and Dries Rooryck
acknowledge support from the National Science Foundation Graduate Research Fellowship
(Grant No. DGE 2140743), the Kempner Institute, FAS Dean's Competitive Fund for Promising
Scholarship, Aramont Fellowship Fund, and the NSF AI-SDM Institute (Grant No. IIS-2229881).

\bibliography{custom}

{
  \hypersetup{linkcolor=black}
  \tableofcontents
}
\clearpage

\appendix

\section{Experimental details}
\label{app:details}

In this section we give the shared training recipe for all training runs
and then spell out, for each experiment, how the training pools were constructed
and exactly which models were trained.

\subsection{Training details}
\label{app:training}

We train GPT-2–architecture decoders~\citep{radford-etal-2019-language} from random initialization at a 512-token context, at the eight total-parameter sizes of Table~\ref{tab:arch}.
Optimizer, batch, and learning-rate settings are shared by all runs and listed in Table~\ref{tab:hyperparams}.
Reproducing the experiments in this paper takes approximately 6{,}000 GPU-hours; the full project, including preliminary experiments, used roughly 16{,}000 GPU-hours.

\begin{table}[H]
\centering\small
\resizebox{\columnwidth}{!}{%
\begin{tabular}{lrrrl}
\toprule
Size & Layers & $d$ & Heads & Hardware \\
\midrule
11M  & 4  & 256  & 4  & 1$\times$H100 \\
22M  & 6  & 384  & 6  & 1$\times$H100 \\
52M  & 4  & 768  & 12 & 1$\times$H100 \\
108M & 12 & 768  & 12 & 1$\times$H100 \\
232M & 16 & 1024 & 16 & 4$\times$H100 (DDP) \\
334M & 24 & 1024 & 16 & 4$\times$H100 (DDP) \\
511M & 24 & 1280 & 20 & 4$\times$H100 (DDP) \\
817M & 25 & 1600 & 25 & 4$\times$H100 (DDP) \\
\bottomrule
\end{tabular}}
\caption{Model architectures (total parameters).
The 11M, 22M, 511M, and 817M sizes appear only in the scaling sweep of Section~\ref{sec:p1}.
DDP runs use synchronous data parallelism on one node with a per-device batch of 16, which keeps the effective batch, learning-rate schedule, and evaluation protocol of the single-GPU runs.}
\label{tab:arch}
\end{table}

\paragraph{Sequence packing and batching:} Documents are tokenized with the joint BPE vocabulary, 
an end-of-sequence token is appended to each document,
and the resulting streams are concatenated and cut into fixed 512-token blocks (following standard GPT-2-style packing: blocks may span document boundaries, no cross-document attention masking is used, and a single final remainder of fewer than 512 tokens is dropped).
Because each pool is packed in a fixed file order without document shuffling, blocks are almost always single-language.
The two languages mix within training only through the shuffling of blocks into batches.
The run's seed controls both the parameter initialization and this block order, so seeds of the same cell train on an identical pool in different orders.
A random 1\% of blocks is held out for the trainer's internal evaluation loss.

\subsection{Emergence ladder (Figure~\ref{fig:p0})}
\label{app:details-rq1}

We train bilingual models at four total-parameter sizes (52M, 108M, 232M, and 334M).
For each size we take the Chinchilla-optimal budget~\citep{hoffmann-etal-2022-training} to be $D^{*} = 20N$ tokens and train one model at each fraction $f \in \{1/20, 1/10, 1/5, 1/4, 1/3, 1/2, 1\}$ of that budget, rounding budgets to the nearest million tokens.
For every (size, fraction) cell we build the training pool by sampling documents from our cleaned monolingual English and German corpora until each language contributes exactly half of the cell's token budget.
We train three seeds per cell at 52M and 108M, and one seed per cell at 232M and 334M (three seeds at the fractions $1/5$, $1/4$, and $1/3$).
The two reference models in Figure~\ref{fig:p0} are trained with the same recipe. The English-only reference model is a 52M model trained for one epoch on 1.028B tokens ($=20N$) that are 99.9\% English and 0.1\% German.
The TongueSwitcher-only (TS-only) reference model is a 52M model trained for one epoch over the full 981.7M-token TongueSwitcher training pool (Section~\ref{sec:data}).
Both references are plotted at their fraction of the 52M Chinchilla budget (1.0 and 0.955, respectively).
Monolingual held-out BPB is computed on 6{,}000 documents per language that are reserved before building training pools.

\subsection{Scaling sweep (Figure~\ref{fig:p1})}
\label{app:details-rq2}

We do the same bilingual corpus construction as the emergence ladder (Figure~\ref{fig:p0}) but expand to a full grid of seven total-parameter sizes (11M, 22M, 52M, 108M, 232M, 511M, and 817M) and seven token budgets (0.5B, 1B, 2.74B, 5.5B, 11B, 24B, and 52B), giving 49 models.
All pools are again 50/50 English--German with zero code-switched documents.
The budgets are nested: the pool for a larger budget contains the pool for each smaller budget as a prefix.
We train one seed per cell, plus three seeds at some cells, which we use to estimate the seed-to-seed noise quoted alongside the fits.
All losses being fit are taken from the final checkpoint of each run, and $N$ counts total parameters including embeddings.

\paragraph{Fitting procedure.}
Each (size, budget) cell contributes one point per metric. Seed replicates are averaged before fitting.
We exclude cells with $D/N_{\mathrm{ne}} < 2$, where $N_{\mathrm{ne}}$ counts non-embedding parameters; this drops the three most data-starved cells (the 0.5B and 1B budgets at 817M and the 0.5B budget at 511M) and leaves 46 points.
The amplitudes $A$ and $B$ are parameterized on a log scale, and we bound $E \in [0, \min L]$ and $\alpha, \beta \in [0.02, 2]$.
We minimize the Huber loss ($\delta = 10^{-2}$) of the residuals in log space, $\log \hat{L} - \log L$, with bounded trust-region least squares (from SciPy) from a fixed initialization ($E{=}0.5$, $\alpha{=}\beta{=}0.2$, $\log A{=}2$, $\log B{=}3$).
Confidence intervals are a nonparametric bootstrap. We just resample the 46 points with replacement 300 times, refit, and report the 2.5th and 97.5th percentiles of each exponent.
The ARE column of Table~\ref{tab:fits} is an extrapolation check. We refit with every 817M-parameter model held out, predict those cells, and report the mean absolute relative error of the predictions.
RMSE($\log L$) is the in-sample root-mean-square of the log residuals of the full fit.

\subsection{Language-composition grid (Figure~\ref{fig:rq3})}
\label{app:details-rq3}

We fix the model size at 108M and train one model for every pair $(D_{en}, D_{de})$ with each budget in $\{0.125, 0.5, 1.37, 2.75, 5.5\}$B tokens, a $5 \times 5$ grid of 25 cells.
Off-diagonal pools are built exactly as in Appendix~\ref{app:details-rq1} but with independent per-language budgets.
The three balanced cells with totals 1B, 2.74B, and 11B reuse the corresponding scaling-sweep pools (Figure~\ref{fig:p1}), which have identical construction.
Each cell is trained with a single seed.
At the replicated balanced cells the seed-to-seed standard deviation of Denglisch switch-span BPB is 0.006--0.02, which we quote in the caption of Figure~\ref{fig:rq3}.

We suspect that the asymmetry between the two directional switch BPB metrics could be due to an asymmetry one will find in almost any monolingual
training corpus from a non-English language.
Specifically, German text contains mid-sentence English borrowings~\citep{onysko-2007-anglicisms}
(e.g. {``Ich hab das Update gestern installiert''}), whereas English text contains almost no
embedded German.
An asymmetry would mean that German data provides a weak supervision channel to model some D$\rightarrow$E switches whereas English is 
not helpful to model E$\rightarrow$D switches.

An audit of 10{,}000 words was performed in each language by one of the authors who is competent at both English and German.
We use a dictionary to find all possible other-language words, then adjust by
excluding named entities, naturalized loanwords, and interlingual homographs.
We estimate around 9.2 English words per 1{,}000 in the German pool versus around 0.2 German words per 1{,}000 in the English pool.
This asymmetry is expected for a monolingual corpus of a language that borrows at a high rate from English.
Our hypothesis for the directional results of Figure~\ref{fig:rq3} is that this residual English in German makes German data helpful to model some D$\rightarrow$E switches,
whereas English data may not provide analogous supervision for E$\rightarrow$D switches.

\subsection{Code-switched data substitution (Figure~\ref{fig:dose_soloweb})}
\label{app:details-rq4}

We fix the total budget at $D = 2.74$B tokens and the model sizes at 52M, 108M, 232M, and 334M.
We vary only the number of code-switched tokens $D_{cs} \in \{9.6, 24, 48, 96, 240, 480, 962\}$ million in the pool.
The code-switched token counts are prefix cuts of the TongueSwitcher training pool in a fixed order, so each larger amount contains every smaller one.
Because TongueSwitcher is mostly German by gold word tags, naively adding it would skew the language balance.
We therefore compute the language mass of the added code-switched tokens from the gold tags for each language and 
we remove the corresponding amount from each language's monolingual allocation.
This way, the total exposure per language stays at $D/2$ throughout.
The $D_{cs}=0$ anchors are the corresponding $(N, 2.74\text{B})$ models from the scaling sweep (Figure~\ref{fig:p1}), which use identical pools.
Each cell is trained with a single seed.
ACS accuracy is computed over the 7{,}397 retained minimal pairs of Section~\ref{sec:setup}.
We use the same scoring as in the ACS paper, a model passes a minimal pair when it assigns lower bits-per-byte to the attested sentence than to the manipulated one.

\section{Training hyperparameters}
\label{app:hyperparams}

Table~\ref{tab:hyperparams} lists the hyperparameters shared by all training runs; per-size architecture settings (layers, model dimension, attention heads) are given in Appendix~\ref{app:training}.

\begin{table}[t]
\centering\small
\resizebox{\columnwidth}{!}{%
\begin{tabular}{ll}
\toprule
Hyperparameters & Values \\
\midrule
Architecture & GPT-2 (decoder-only) \\
Vocabulary size & 30{,}000 (joint English--German) \\
Max.\ sequence length & 512 \\
Effective batch size & 64 sequences (32{,}768 tokens) \\
Optimizer & AdamW \\
Adam betas & (0.9, 0.999) \\
Adam epsilon & $10^{-8}$ \\
Learning rate & $5 \times 10^{-4}$ \\
Learning rate scheduler & linear decay \\
Warmup steps & 5\% of total steps \\
Weight decay & 0.01 \\
Max.\ gradient norm & 1.0 \\
Dropout & 0.1 \\
Mixed precision & bf16 \\
Number of training steps & token budget / 32{,}768 \\
\bottomrule
\end{tabular}}
\caption{Hyperparameters used to train all models.}
\label{tab:hyperparams}
\end{table}

\section{Evaluation details}
\label{app:evaluation}

Here we give further details and statistics on our evaluation methods.

\subsection{Switch BPB vs.\ switch-point BPB}
\label{app:span-point}
Switch BPB (all tokens of the first word after a switch) and switch-point BPB (only the first token after a switch) are very closely related.
Table~\ref{tab:span-point} shows Pearson $r \geq .985$ and Spearman $\rho \geq .976$ between them across the final models of every training family.
Switch-point BPB is ${\sim}0.25$ BPB above span on Denglisch.
The offset comes from tokenization: 33\% of Denglisch switch words split into multiple BPE tokens, and the first token carries the most surprisal.

\begin{table}[H]
\centering\small
\resizebox{\columnwidth}{!}{%
\begin{tabular}{lccc}
\toprule
CS eval set & Pearson $r$ & Spearman $\rho$ & point $-$ span \\
\midrule
Denglisch      & .988 & .991 & .25 \\
TongueSwitcher & .996 & .998 & .08 \\
\bottomrule
\end{tabular}}
\caption{Correlations between the two metrics across the 160 final models trained for our results.
Point $-$ span is the mean offset in BPB.
No conclusion in this paper depends on the choice between these two metrics.}
\label{tab:span-point}
\end{table}

\subsection{MonoWeb filters not strong enough for our purposes}
\label{app:monoweb}

We validate all our results by training and evaluating not only on our filtered fineweb corpus, but also on the English and German splits of the \mbox{MonoWeb~\citep{shao-etal-2026-role}}
corpus, which uses FineWeb-Edu for English and Fineweb-2 for German where mixed-language documents have been removed.
The MonoWeb pipeline for removing mixed-language documents also uses NLTK and sentence-level language identification (LID).
The language-level entropy filter they use roughly corresponds to selecting candidate documents for removal
as those with more than 2.2 \% mixing by length. We want stronger guarantees on the monolinguality of our corpuses
so as to be as certain as we can that any emergent
code-switching we see is not due to residual mixed-language documents. We summarize our findings about language contamination
in MonoWeb in \mbox{Table~\ref{tab:monoweb-lid-audit-1k}}.

\begin{table*}[t]
    \centering
    \small
    \begin{tabular}{lrrr}
      \toprule
      Pool & $N$ &
      \shortstack{Docs w/\\$\geq$1 off-lang sent.} &
      \shortstack{Share of sentences\\off-lang} \\
      \midrule
      MonoWeb-deu & 1000 & 8.8\% & 1.31\% \\
      MonoWeb-eng & 1000 & 2.3\% & 0.37\% \\
      \bottomrule
    \end{tabular}
    \caption{\textbf{Language contamination in MonoWeb on a sample of 1{,}000 documents.}
      Sentences are segmented with NLTK Punkt~\citep{kiss-strunk-2006-unsupervised} and language-identified with fastText \texttt{lid.176}~\citep{joulin-etal-2017-bag}, calculated only on sentences of 25+ alphanumeric characters with a confident prediction (top-1 probability $>0.5$).
      A sentence counts as off-language when its predicted language is not the pool's language (i.e. German for MonoWeb-deu).
    }
    \label{tab:monoweb-lid-audit-1k}
  \end{table*}

We also choose to use Fineweb-1 (English) and Fineweb-2 (German) as these two seem to have more similar distributional characteristics.
English Fineweb-Edu, as is used by MonoWeb, keeps higher educational value English content, which means the average doc length in whitespace-separated
words is 758 for FineWeb-Edu EN, whereas it is 440 for FineWeb2-DE and 520 for Fineweb-EN.

\subsection{Size and language-balance of code-switching corpora}
\begin{figure*}[t]
  \centering
  \includegraphics[width=0.92\textwidth]{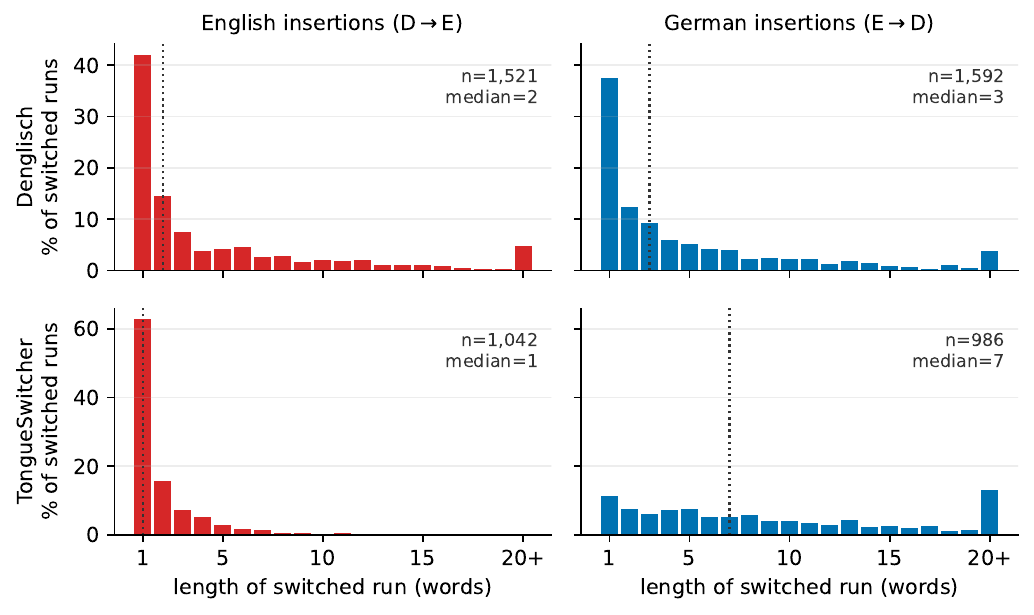}
  \caption{\textbf{Denglisch switches are balanced across directions, whereas TongueSwitcher uses German as the main (matrix) language with short English insertions.}
  Lengths of switched runs in the two code-switching eval corpora, by the language switched into (dotted line = median).
  The English insertions in TongueSwitcher are short (median 1 word) and its German runs are long returns to the matrix language (median 7).}
  \label{fig:insertion-lengths}
\end{figure*}

This section characterizes how the two code-switching corpora differ.
Table~\ref{tab:cs-corpora} reports sizes, language balance, and switch-point counts for both code-switching corpora.
Figure~\ref{fig:insertion-lengths} shows histograms of switched-run lengths in Denglisch and TongueSwitcher.

\begin{table*}[t]
  \centering
  \small
  \setlength{\tabcolsep}{4.5pt}
  \begin{tabular}{ll rrr ccc rr}
  \toprule
  Corpus & Split & Posts & BPE & Words & \%D & \%E & \%Oth. & $D{\rightarrow}E$ & $E{\rightarrow}D$ \\
  \midrule
  TongueSwitcher & Train & 24.6M & 962M & 607M & 86.0 & 13.3 & 0.7 & 34.2M & 35.3M \\
   & Eval & 1{,}252 & 46.6k & 32.6k & 91.2 & 8.5 & 0.4 & 1{,}042 & 986 \\
   & Combined & 24.6M & 962M & 607M & 86.0 & 13.3 & 0.7 & 34.2M & 35.3M \\
  \midrule
  Denglisch & Train & 30{,}603 & 6.77M & 4.59M & 42.1 & 33.6 & 24.3 & 105{,}456 & 110{,}402 \\
   & Eval & 962 & 0.10M & 66.5k & 39.6 & 39.9 & 20.5 & 1{,}521 & 1{,}592 \\
   & Combined & 31{,}565 & 6.87M & 4.66M & 42.1 & 33.7 & 24.2 & 106{,}977 & 111{,}994 \\
  \bottomrule
  \end{tabular}
  \caption{\textbf{Denglisch has over $30\times$ less data than TongueSwitcher, making it a good out-of-distribution code-switching evaluation set.}
  Words are whitespace-separated. BPE counts use our 30k tokenizer.
  Tag percentages are over all word-level tags.
  For TongueSwitcher, Other is intra-word mixed (M) and punctuation is tagged D/E;
  for Denglisch, Other includes punctuation and shared/mixed labels (O, SE, SD, SO, M).
  Switch points are D/E alternations. }
  \label{tab:cs-corpora}
  \end{table*}

\subsection{Comparing switch difficulty across directions}
\label{app:directions}

The two directional Switch BPB metrics score words of different languages.
German switch words are longer than English ones (7.9 vs.\ 5.4 bytes on average in Denglisch).
Per byte, D$\rightarrow$E switches appear roughly 20\% harder across our $D=20N$ models in terms of Switch BPB.
Measured instead in total bits per switch word, this reverses, with E$\rightarrow$D switch words costing more bits (Table~\ref{tab:directions}).
We thus do not interpret a comparison in BPB across directions as a difference in difficulty between the switch directions.

\begin{table}[H]
\centering\small
\begin{tabular}{lcc}
\toprule
 & Switch BPB & bits per switch word \\
\midrule
Ger.$\rightarrow$Eng. & 2.50 & 13.5 \\
Eng.$\rightarrow$Ger. & 2.05 & 16.2 \\
\bottomrule
\end{tabular}
\caption{Directional switch cost in the two units, averaged over the $D=20N$ models of Figure~\ref{fig:p0} (final checkpoints, Denglisch).
Scored switch words average 5.4 bytes in English and 7.9 in German, so the per-byte and per-word orderings reverse.}
\label{tab:directions}
\end{table}

\subsection{Tokenizer control: no code-switched text in BPE training}
\label{app:tokctrl}

Our shared tokenizer is trained on the union of all data seen by our models, which
includes the code-switched corpora, so that no model comparison is complicated by
differing tokenization. As a control for whether this exposure affects Switch BPB, we
trained a second 30k BPE tokenizer exclusively on the filtered monolingual corpora and retrained certain bilingual models from
scratch with it at $\tfrac{1}{3}$ of the Chinchilla-optimal budget. Because bits-per-byte
is tokenizer-independent, the two tokenizers can be compared directly on the same
evaluation text. Switch-point BPB matches the original models at equal token budget to
within $0.3\%$ (Table~\ref{tab:tokctrl}). Therefore, our analysis comparing Switch BPB of models
should be unaffected by the fact that our tokenizer was
trained on code-switched data.

\begin{table}[H]
\centering\small
\begin{tabular}{lcc}
\toprule
Switch-point BPB & mono-only tok. & union tok. \\
\midrule
52M @ 0.34B tokens & 2.612 & 2.606 \\
108M @ 0.72B tokens & 2.519 & 2.517 \\
\bottomrule
\end{tabular}
\caption{Bilingual models retrained with a tokenizer that never saw code-switched text have a 
closely matching Switch BPB to the BPB of the models in the paper.}
\label{tab:tokctrl}
\end{table}

\section{Disentangling Switch BPB}
\label{app:decomp}

Switch BPB, analogous to $P(\text{word} \mid \text{context}),$ can be decomposed into two
factors that are both important for code-switching ability:
\begin{itemize}
\item[(a)] the tendency to switch languages in the correct place, i.e.\
$P(\text{language} \mid \text{context})$, and
\item[(b)] prediction of switch words, i.e.\
$P(\text{word} \mid \text{language}, \text{context})$.
\end{itemize}
Switch BPB captures these two factors in one metric that is interpretable for
comparisons in our controlled training experiments. Here we isolate the two factors in a
follow-up experiment by partitioning the vocabulary into disjoint sets of English and
German word-initial tokens. Then
$P(\text{language})$ is the total probability mass on that language's word-initial
tokens at the position opening the word, and
$P(\text{correct word} \mid \text{language})$ is the probability of the correct word, i.e. the product over its subword tokens, divided by that mass.
These two factors are calculated at every switch and non-switch position
in the gold eval split of Denglisch.

\paragraph{Coverage.} Word-initial tokens are assigned to a language by lookup in the
TongueSwitcher lexicons, with interlingual homographs excluded: of 19{,}125 word-initial
vocabulary entries, 6{,}838 are assigned to English ($V_E$) and 9{,}118 to German
($V_D$), with 3{,}169 excluded as ambiguous or out-of-lexicon. We compute
\begin{equation*}
P(E \mid c) \;=\; \frac{\sum_{t \in V_E} P(t \mid c)}{\sum_{t \in V_E \cup V_D} P(t \mid c)},
\end{equation*}
i.e.\ the language probability is normalized within the mass covered by the two language
sets.
We only count instances where the word's first token is itself in its
language's set, which holds for $68\%$ of the 3{,}036 switch positions and $77\%$ of the
49{,}250 non-switch positions. Because the partition, the gold text, and its
tokenization are fixed, the same positions are used in computation for every
model, so comparisons across models are unaffected by the exclusions of the minority of words.

\subsection{Placement and word choice}
\label{app:decomp-results}

Table~\ref{tab:decomp} reports both factors for models we trained that are near-Chinchilla in token-to-parameter ratio,
 alongside our English-only reference model and the code-switching specialist (Figure~\ref{fig:p0}; Appendix~\ref{app:details-rq1}).
\begin{itemize}
\item[(a)] As we see in the first three rows,
bilingual models are strong at knowing at what positions to place probability mass on the other
language, and become slightly stronger with scale: the probability of
a language switch is ${\sim}0.37$ at true switch points versus ${\sim}0.06$ at
non-switch points already at 52M, with placement AUROC $0.853$--$0.864$. Knowing switch-word placement does not require scale.
The English-only model has some placement strength too, (AUROC $0.785$), but it is lower than every bilingual
model. The code-switching specialist, despite far lower Switch BPB, discriminates positions worse
($0.831$) since it assigns high other-language mass also at non-switch positions ($0.107$).
\item[(b)] Scale helps prediction of words in the target language: given the correct
language, the mean probability of the correct switch word doubles with scale
($0.035 \rightarrow 0.070$, last three rows). We also find that picking the correct word
at switch points tracks general target-language competence at non-switch positions
($0.113 \rightarrow 0.183$).
Restricting the comparison to the words that we can match in switch and non-switch positions in Denglisch, and then taking the ratio (row 6)
shows us how word-choice ability is improving faster with scale for code-switched positions than for non-code-switched positions ($0.44$--$0.51$),
which indicates that scale is providing a specific benefit to using the switched context for predicting the switch word.
\end{itemize}
Overall, these results show that the decrease with scale we see with Switch BPB
is the result of the model knowing in what positions to switch (which the models know well without the need for scale)
and the result of rising competence at picking the correct word given an off-language context.

\begin{table*}[t]
\centering\small
\begin{tabular}{lrrrrrrr}
\toprule
Denglisch gold positions & 52M & 108M & 232M & 511M & 817M & eng-only & CS spec. \\
\midrule
$P(\text{other lang})$ at switch sites & 0.37 & 0.37 & 0.38 & 0.39 & 0.40 & 0.38 & 0.40 \\
$P(\text{other lang})$ at non-switch sites & 0.060 & 0.059 & 0.057 & 0.056 & 0.055 & 0.124 & 0.107 \\
Placement AUROC & 0.853 & 0.855 & 0.859 & 0.860 & 0.864 & 0.785 & 0.831 \\
$P(\text{word} \mid \text{lang})$ at switch sites & 0.035 & 0.039 & 0.051 & 0.062 & 0.070 & 0.015 & 0.033 \\
$P(\text{word} \mid \text{lang})$ at non-switch sites & 0.113 & 0.130 & 0.149 & 0.168 & 0.183 & 0.078 & 0.089 \\
Ratio of the above, word-matched & 0.44 & 0.41 & 0.46 & 0.49 & 0.50 & 0.32 & 0.51 \\
\bottomrule
\end{tabular}
\caption{Isolating likely improvements in Switch BPB into where to switch and what word to switch over the near-Chinchilla
ladder, with an English-only 52M reference and the code-switching specialist (52M).
Placement AUROC is the probability that a randomly chosen true switch position receives
higher predicted mass on the other language than a randomly chosen non-switch position
($0.5$ = chance). The last row divides $P(\text{word} \mid \text{lang})$ at switch sites by $P(\text{word} \mid \text{lang})$ at non-switch sites,
but only over words with matching surface forms at switch and non-switch positions so we have the strongest control
on differing lexical difficulty at switch and nonswitch positions.}
\label{tab:decomp}
\end{table*}

\subsection{Excess switch BPB over matched monolingual baselines}
\label{app:decomp-excess}

We measure how improvements in Switch BPB compare against monolingual
improvements by measuring the gap ($\Delta = \text{Switch BPB} - \text{Mono BPB}$) over
three baselines: (i) the same surface form (with capitalization) in
up to 20 contexts from the monolingual corpus of the target-word's gold-tagged language;
(ii) the same word at non-switch positions elsewhere in Denglisch (which holds
domain fixed) and (iii) all non-switch words in Denglisch. This
$\text{Switch BPB} - \text{Mono BPB}$ metric can be interpreted as how much more
difficult the model finds code-switching relative to monolingual modeling.

\begin{table}[H]
\centering\small
\setlength{\tabcolsep}{2pt}
\begin{tabular}{lrrrrr}
\toprule
BPB (bits/byte) & 52M & 108M & 232M & 511M & 817M \\
\midrule
Tokens seen & 2.74B & 2.74B & 5.5B & 11B & 24B \\
Switch BPB & 2.53 & 2.47 & 2.39 & 2.32 & 2.26 \\
\midrule
Same word, monoling. & 1.48 & 1.37 & 1.26 & 1.16 & 1.10 \\
\quad ($\Delta$) & (1.05) & (1.11) & (1.13) & (1.15) & (1.17) \\
Same word, non-sw. & 1.51 & 1.43 & 1.37 & 1.31 & 1.26 \\
\quad ($\Delta$) & (1.02) & (1.04) & (1.02) & (1.01) & (1.00) \\
All non-switch & 1.39 & 1.32 & 1.25 & 1.19 & 1.15 \\
\quad ($\Delta$) & (1.14) & (1.15) & (1.14) & (1.13) & (1.11) \\
\bottomrule
\end{tabular}
\caption{Scale reduces every monolingual BPB at a similar rate to Switch BPB, so
the excess stays roughly constant or increases slightly.
Switch BPB against three matched monolingual baselines.
$\Delta$ is the excess of Switch BPB over the
baseline.}
\label{tab:excess}
\end{table}

As Table~\ref{tab:excess} shows,
against the same words in monolingual contexts the $\Delta$ widens from $1.05$ to $1.17$
BPB between 52M and 817M, and against the domain-matched baselines it is flat. Our
results show that bigger models find code-switching more difficult relative to their
(stronger) monolingual abilities, despite being better at code-switching in absolute
terms.

\section{Generation analysis}
\label{app:generations}
We give further details and results as to how our models code-switch in generations.

\subsection{Generation sweep}
\label{app:gen-sweep}
We generate 48-token completions from all 49 bilingual models trained in the sweep of Figure~\ref{fig:p1}, at eleven sampling temperatures ($0$--$1.0$, where $0$ is greedy decoding), five sampling seeds, and 463 prompts.
The set of prompts we use consists of: (a) prefixes from gold-annotated TongueSwitcher tweets, binned by how many switches they contain (one to four), (b) 50 longer LLM-written prompts with a high rate of intra-sentence switching, and (c) 50 Denglisch-sourced prompts.
Running these over our models gives us ${\sim}1.25$M completions, which we then tag for language with the TongueSwitcher tagging pipeline.
Unless otherwise noted, generation plots use only the TongueSwitcher prefixes.
Each plotted point is the mean over five sampling seeds, with error bars showing the seed-to-seed standard deviation.
When a plot reports a single value per model size, we further average over the seven data budgets trained at that size.

\paragraph{Metric.}
From each completion's word-level language tags we compute a single metric: the share of all completions containing a \textbf{multiword switch} -- a run of two or more consecutive lexical words in the completion's minority language.
We found from an audit of 50 tagged completions that single-word ``switches'' do not often correspond to what a human would deem real code-switching.
Single-word switches are often naturalized anglicisms (\emph{Partner}, \emph{Internet}) or web artifacts (URLs, hashtags, table metadata).
Therefore, the multiword switch criterion is a reasonable, conservative definition of what counts as code-switching.
Switches are counted over the completion text only. Thus, a language change at the boundary between the prefix and the completion does not count.

\paragraph{Tagging.}
The tagger is the TongueSwitcher pipeline, which agrees with gold word-level tags on the TongueSwitcher test set at 97.2\%.
Our generations are in-domain for the tagger, as it was designed for German-matrix text with English embedded words.
Above $T \approx 0.7$, completions increasingly degenerate into agrammatical text whose spurious language alternations inflate tagged switch counts, so we treat rates above this temperature as unreliable and report $T \leq 0.7$.

\begin{figure}[t]
  \centering
  \includegraphics[width=0.9\columnwidth]{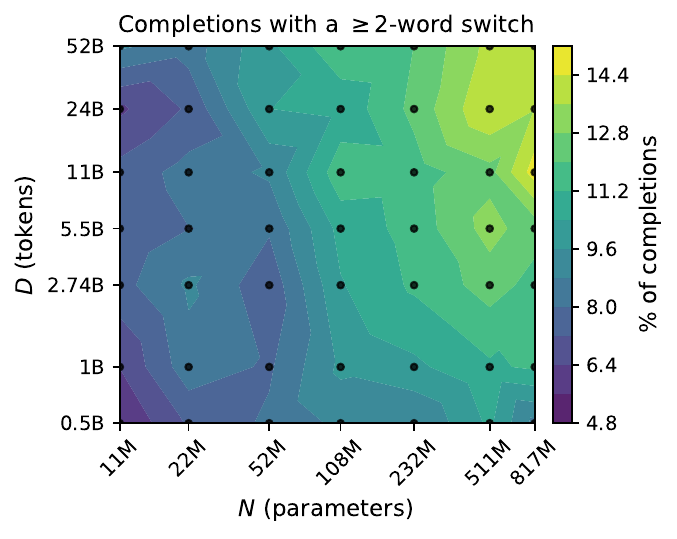}
  \caption{Multiword-switch share over generations increases with both model size and data over the $(N,D)$ sweep ($T{=}0.6$, TongueSwitcher prompts), which agrees with the Switch BPB landscape of Figure~\ref{fig:p1}.}
  \label{fig:gen-grid-mw}
\end{figure}

\begin{figure}[t]
  \centering
  \includegraphics[width=\columnwidth]{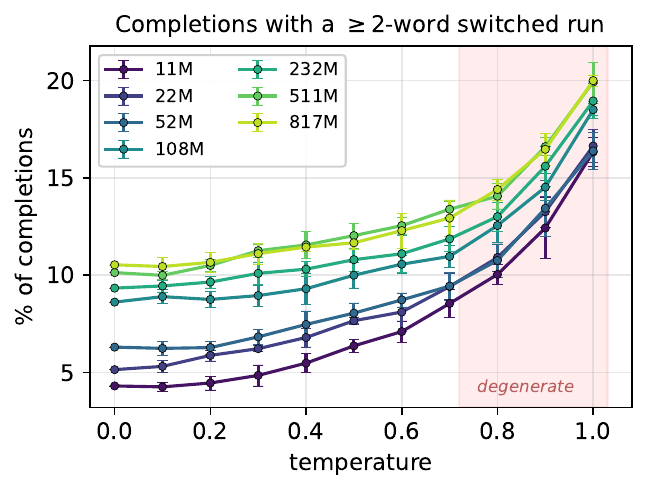}
  \caption{Share of completions containing a switched run of $\geq$2 consecutive words, by size and temperature. The ordering by size holds even at greedy decoding.}
  \label{fig:gen-multiword}
\end{figure}

\begin{figure}[t]
  \centering
  \includegraphics[width=\columnwidth]{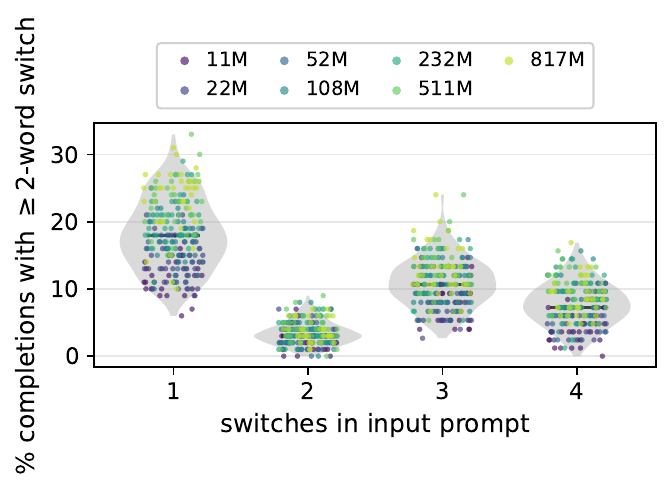}
  \caption{Multiword-switch share by the number of switches in the input prompt ($T{=}0.6$). Each point is one (model, seed) share. The violin plots show the distribution over all 49 models $\times$ 5 seeds. Within every bin larger models (lighter points) switch more; across bins the relation is non-monotone.}
  \label{fig:gen-inout}
\end{figure}

\paragraph{Findings.}
Figure~\ref{fig:gen-multiword} shows the share of multi-word switching in completions against temperature.
The share of multi-word switching slightly increases from greedy decoding up to $T \approx 0.7$.
Although completions above $T \approx 0.7$ still get tagged as switching, they are increasingly degenerate and do not represent grammatical sentences or code-switching.
As an example, a typical completion at $T=0.8$ is a sentence-repeating loop, such as \emph{``Wien is no mehr das. Wien is no mehr das. [\dots]''}.
Figure~\ref{fig:gen-grid-mw} maps the metric over the $(N,D)$ plane.
The rate of switching in generations increases almost threefold with model size and data (${\sim}8\%$ to ${\sim}21\%$ of completions at $T{=}0.6$), mirroring the trend in the Switch BPB landscape of Figure~\ref{fig:p1}.
Figure~\ref{fig:gen-inout} varies the switchiness of the input.
Within every prompt bin larger models switch more, but across bins we find no evidence that switchier inputs produce more switching in the output.
We attribute the relation being non-monotone to content differences between the prompt bins.

\subsection{Human evaluation of generated code-switches}
\label{app:heval}

On a random sample of 50 input--output pairs from the 817M bilingual model at
temperature $0.6$, one of the authors who is fluent in German annotated along three axes: did
the model produce a code-switch (0--1), how grammatically coherent is the completion
(1--5), and is the switch natural (1--5). We find that the percent of completions
containing a code-switch is $24\%$, and among these, the average naturalness is $3.42/5$
and coherency is $3.50/5$. We wish to highlight that outputs from GPT-2-scale models,
code-switched or not, are difficult to assess for grammaticality or coherency because of
the unreliable overall generation ability of these models.

\subsection{Granularity of generated switches}
\label{app:granularity}

Figure~\ref{fig:insertion-lengths} reports the distribution of code-switched run
lengths in our evaluation corpora; here we additionally report the distribution of
code-switched run lengths in the outputs of our models
(Table~\ref{tab:granularity}). Most switched components are short intra-sentential
phrases and words, with a tail of longer switches, such as the generations shown in
Table~\ref{tab:gen-examples}. This distribution in generation switch run lengths approximately tracks the distribution of
switch-run lengths found in the Denglisch corpus.

\begin{table}[H]
\centering\small
\setlength{\tabcolsep}{3.5pt}
\begin{tabular}{lrrrr}
\toprule
 & \%$=1$ word & \%$=2$ & \%$\geq 3$ & mean \\
\midrule
Denglisch gold & 56 & 15 & 29 & 2.74 \\
Generations & 64 & 17 & 19 & ${\sim}2.0$ \\
\bottomrule
\end{tabular}
\caption{The distribution of length of runs of switched words: Denglisch gold (per run) versus our
bilingual models' generations at $T{=}0.6$ (longest embedded run per completion in case of multiple runs).}
\label{tab:granularity}
\end{table}

\section{Chinese--English replication}
\label{app:zh}

\paragraph{RQ1 replication: setup.}
We replicate the setup of RQ1 on Chinese--English, training 46 total models. We
take FineWeb documents and keep documents that do not contain off-script
characters, and train a 30k BPE tokenizer on the union of the two corpora. We train
bilingual models of 52M/108M/232M/334M parameters at up to nine token budgets each (from
$\tfrac{1}{20}\times$ to $4\times$ Chinchilla-optimal). We additionally train a code-switch specialist. We
evaluate Switch BPB on the ASCEND corpus of spontaneous Mandarin--English code-switching
\citep{lovenia-etal-2022-ascend}, with word language tags derived from script.

\begin{figure*}[t]
  \centering
  \includegraphics[width=0.9\textwidth]{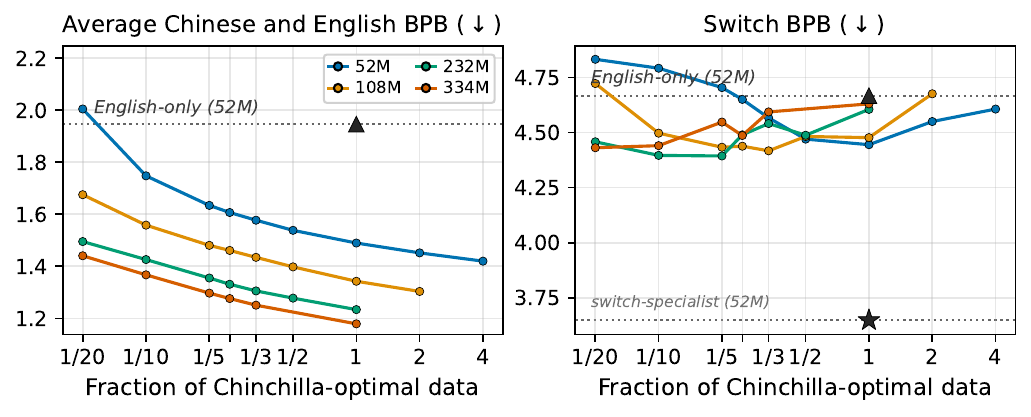}
  \caption{Chinese--English results in the format of
  Figure~\ref{fig:p0}. Left: average monolingual BPB improves smoothly with model size
  and data, as in German--English. Right: ASCEND Switch BPB is non-monotone in data,
  rises with model size at the Chinchilla-optimal budget, stays close to the
  English-only reference BPB, never approaches the switch specialist.}
  \label{fig:zh-ladder}
\end{figure*}

\paragraph{RQ1 replication: results.}
Our results (Figure~\ref{fig:zh-ladder}) are evidence that the phenomenon of emergent code-switching
 is much more limited in different-script language pairs. Chinese--English Switch BPB
does not consistently drop with scale: at the Chinchilla-optimal budget it rises with
model size ($4.44 \rightarrow 4.63$ from 52M to 334M), and along the data dimension it
is non-monotone: Switch BPB bottoms out below the optimal budget and worsens from
there, with larger models turning up earlier (between $\tfrac{1}{3}\times$ and
$1\times$ for 52M/108M, and already by $\tfrac{1}{10}\times$ for 232M/334M), even as
monolingual BPB continues to improve.
Bilingual models do not beat a switching specialist
(3.65). An ACS-style minimal-pair accuracy on Chinese--English does not discriminate between
any of the models in
this regime (all models, including the English-only reference, score $0.60$--$0.69$).
Though we do see code-switched generations when conditioning on code-switched prefixes,
they are noticeably less fluent than in the German--English setting, and sometimes
resemble the broken output of an out-of-distribution model.
We take this as partial evidence that script sharing or token sharing may be important for the emergence of
code-switching.
\IfFileExists{CJKutf8.sty}{Table~\ref{tab:zh-gen-examples} shows
examples we cherry-picked of different kinds of generation behavior.}{}

\paragraph{RQ3 replication: setup.}
We also replicate the substitution experiment of RQ3 (Section~\ref{sec:p3}) on Chinese--English. At a
fixed training budget of 2.74B tokens, we substitute part of the monolingual mix with
naturally code-switched text, taking the most mixed-language documents among those
rejected from the monolingual corpora (9.6M, 96M, 480M, and 960M tokens). We then
train 52M and 108M models for each amount of code-switched data. As a reference we use the dense code-switch
specialist (52M) trained only on the most-mixed documents.

\begin{figure}[t]
  \centering
  \includegraphics[width=0.85\columnwidth]{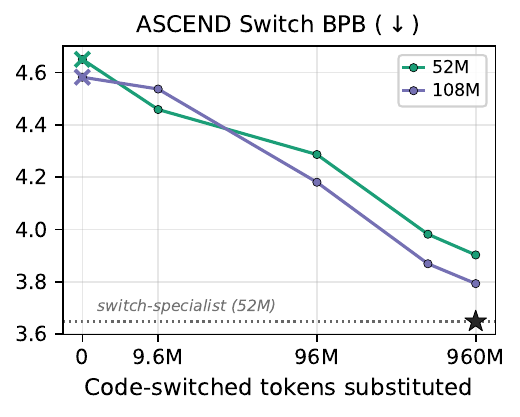}
  \caption{Chinese--English substitution experiment (RQ3 replication): ASCEND
  Switch BPB against the number of naturally code-switched tokens substituted into the
  fixed 2.74B-token training mix. The dotted line is the dense code-switch specialist (52M).}
  \label{fig:zh-dose}
\end{figure}

\paragraph{RQ3 replication: results.}
Code-switched data lowers Chinese--English Switch BPB
substantially (Figure~\ref{fig:zh-dose}): at the fixed budget, ASCEND Switch BPB falls
monotonically with dose, from $4.65$ to $3.90$ (52M) and from $4.58$ to $3.79$ (108M),
approaching the specialist ($3.65$), while monolingual BPB is unchanged
(${\pm}0.01$). This mirrors the German--English substitution result of RQ3.
This means that in the English--Chinese setting, we gain code-switching fluency through code-switched data.


\providecommand{\zhtrans}[1]{\textcolor{teal}{\footnotesize\itshape #1}}
\IfFileExists{CJKutf8.sty}{%
\begin{table*}[t]
\centering\small
\begin{CJK}{UTF8}{gbsn}
\begin{tabular}{p{0.05\textwidth}p{0.36\textwidth}p{0.48\textwidth}}
\toprule
 & Prompt & Completion \\
\midrule
\multicolumn{3}{l}{\emph{Locally coherent code-switched generations}} \\
\addlinespace[2pt]
334M & 酒店 Golden Bay Resorts - Kuvathur\newline ECR opp Kuvathur Police Station Near mahabalipuram - Kuvathur1-877-662-6988\newline 欢迎 & 您访问我们的网站，我们将竭诚为您服务！\newline - 酒店 Golden Bay Resorts - Kuvathur\newline - Kuvathur Police Station Near mahabalipur\dots \newline \zhtrans{``[Welcome] to our website. We will do our utmost to serve you!''} \\
\addlinespace
334M & 2014年"种子奖"：开放申请 di, feb &  or just something that you can’t afford, 那么就是可以通过长时间的观察来判断这个东西是否有问题。\newline 在日常生活中，我们 \newline \zhtrans{``\dots then one can determine through prolonged observation whether there is a problem with this thing. In our daily lives, we\dots''} \\
\addlinespace
\midrule
\multicolumn{3}{l}{\emph{Degenerate or contextually inappropriate generations}} \\
\addlinespace[2pt]
108M & 就是美国学校的exchange的话托福toefl toefl & \emph{[empty]} \\
\addlinespace
108M & 404 Error 找不到这个页面啊，泪。\newline 请CTRL+F5重新 & 评论 \newline {\footnotesize\itshape prompt+completion: ``404 Error, can't find this page, sob. Please press CTRL+F5 to comment again.''} \\
\addlinespace
\bottomrule
\end{tabular}
\end{CJK}
\caption{Curated Chinese--English completions from models with sampling temperature $T{=}0.6$ starting from code-switched prefixes.
Translations of generated Chinese in italics.
Top: the first completion correctly completes the Chinese welcome construction
and switches back to English, though much of its English is copied from the prompt and the generation is nonsensical in meaning.
The second generation switches mid-sentence, using a Chinese discourse connective to continue the
English clause without copying.
Bottom: given a conversational code-switched prompt the
model produces no continuation at all. In the last row we see a grammatically possible but
pragmatically inappropriate completion.}
\label{tab:zh-gen-examples}
\end{table*}
}{\textcolor{red}{[zh examples table omitted: CJKutf8 not installed in this TeX build.]}}

\section{Analyses on TongueSwitcher and MonoWeb}
\label{app:robustness}

\begin{figure*}[p]
  \centering
  \includegraphics[width=0.62\textwidth]{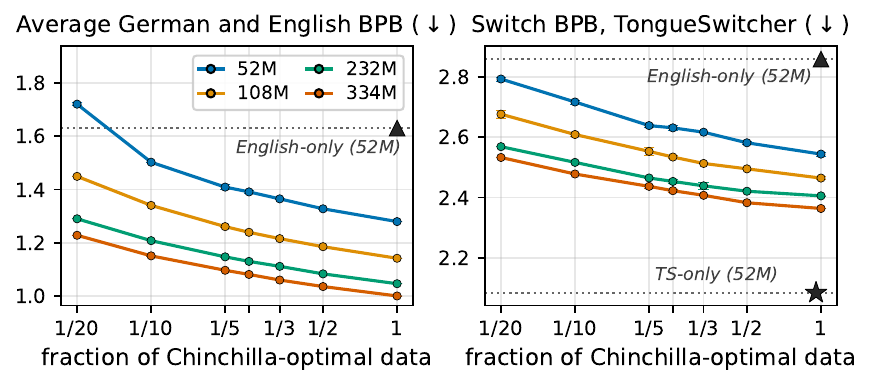}
  \caption{The emergence ladder of Figure~\ref{fig:p0} with Switch BPB evaluated on the TongueSwitcher held-out set instead of gold Denglisch (same trained models).}
  \label{fig:p0-ts}
\end{figure*}

\begin{figure*}[p]
  \centering
  \includegraphics[width=0.62\textwidth]{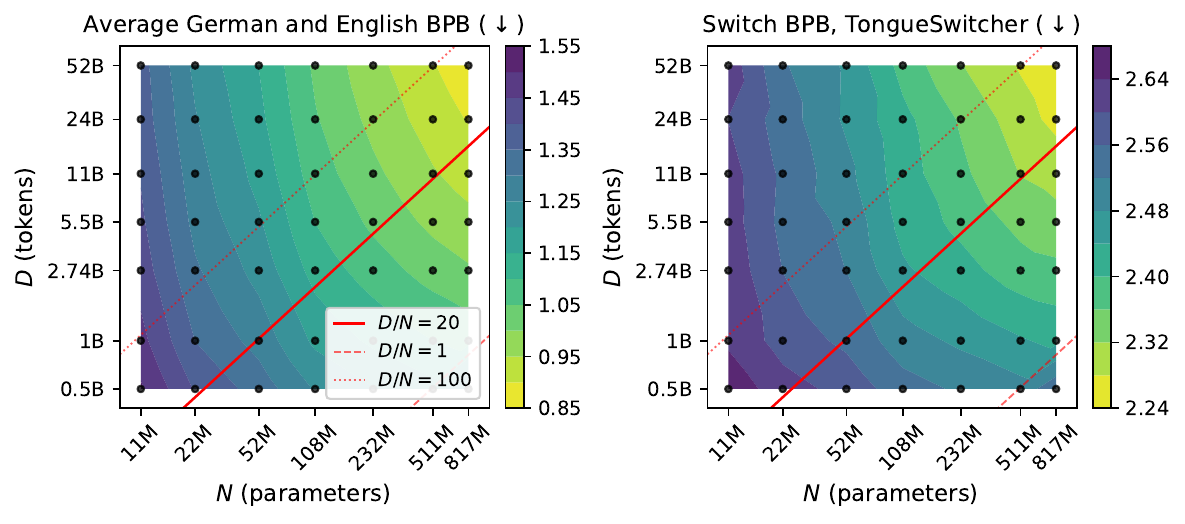}
  \caption{The $(N,D)$ landscape of Figure~\ref{fig:p1} with Switch BPB evaluated on TongueSwitcher.}
  \label{fig:p1-ts}
\end{figure*}

\begin{figure*}[p]
  \centering
  \includegraphics[width=1.0\textwidth]{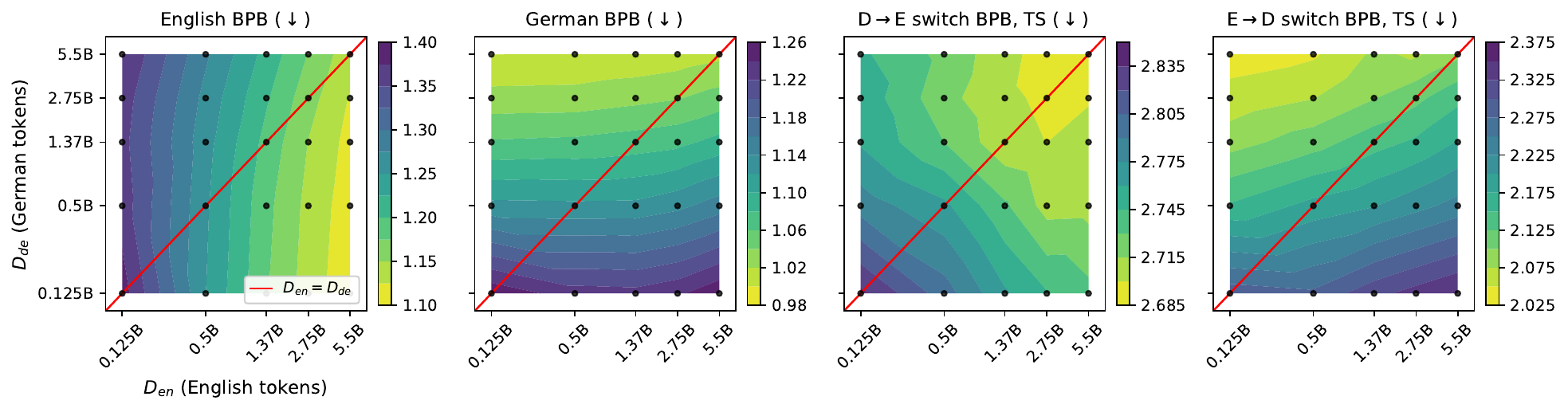}
  \caption{The language-composition grid of Figure~\ref{fig:rq3} with Switch BPB evaluated on TongueSwitcher (same trained models).}
  \label{fig:p2-ts}
\end{figure*}

\begin{figure*}[p]
  \centering
  \includegraphics[width=0.88\textwidth]{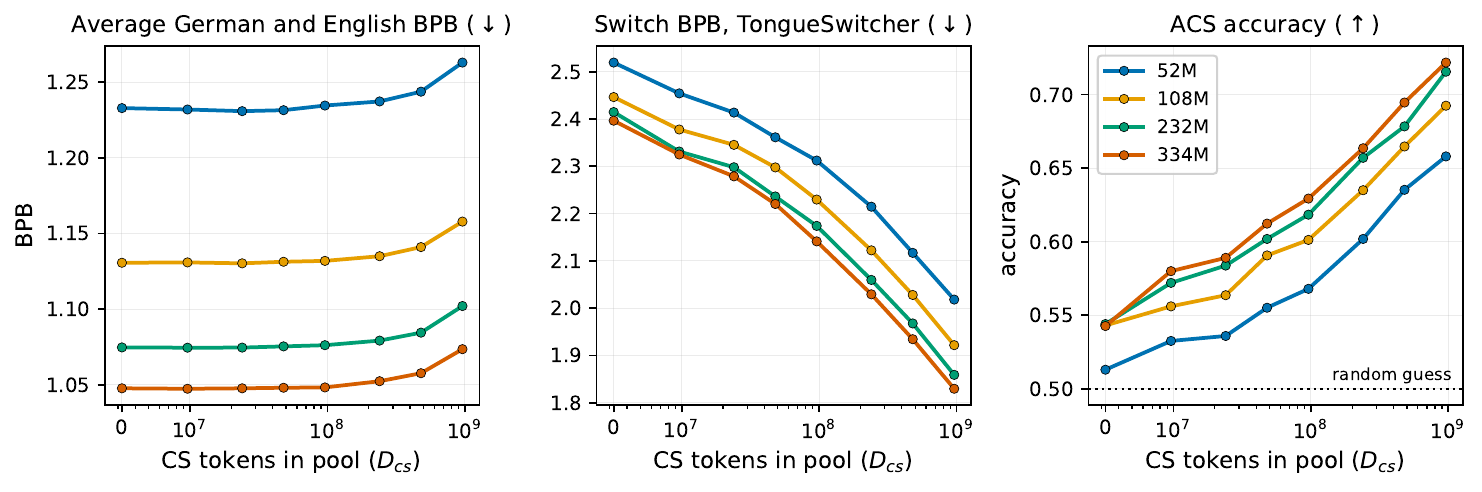}
  \caption{The code-switched data substitution experiment of Figure~\ref{fig:dose_soloweb} with Switch BPB evaluated on TongueSwitcher (same trained models; the monolingual and ACS panels are unchanged).}
  \label{fig:dose-ts}
\end{figure*}

This section gives brief analyses of the main-text figures in two variations, training on MonoWeb instead of our datasets, and evaluating on TongueSwitcher (in-domain code-switching) versus Denglisch.
Figures~\ref{fig:p0-ts}--\ref{fig:dose-ts} keep the models of the main text and only change 
the code-switching eval set from Denglisch to the TongueSwitcher held-out set. That is thus an in-domain code-switching eval set.

\begin{figure*}[p]
  \centering
  \includegraphics[width=0.80\textwidth]{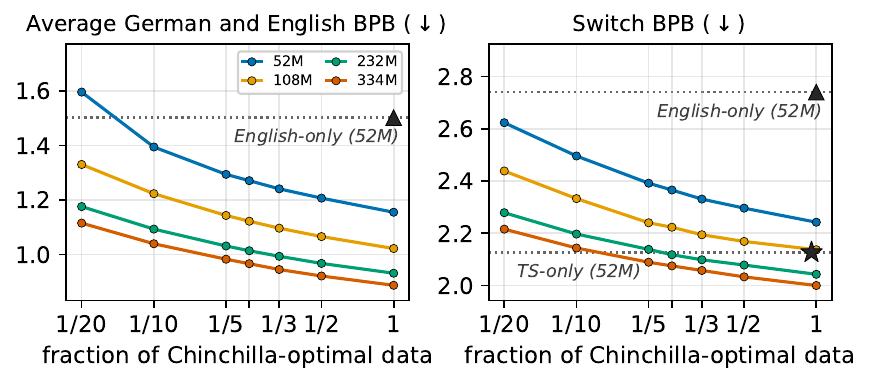}
  \caption{The emergence ladder of Figure~\ref{fig:p0} with models trained on MonoWeb instead of SoloWeb (same sizes and budget fractions, three seeds; gold Denglisch eval).}
  \label{fig:p0-mw}
\end{figure*}

\begin{figure*}[p]
  \centering
  \includegraphics[width=0.74\textwidth]{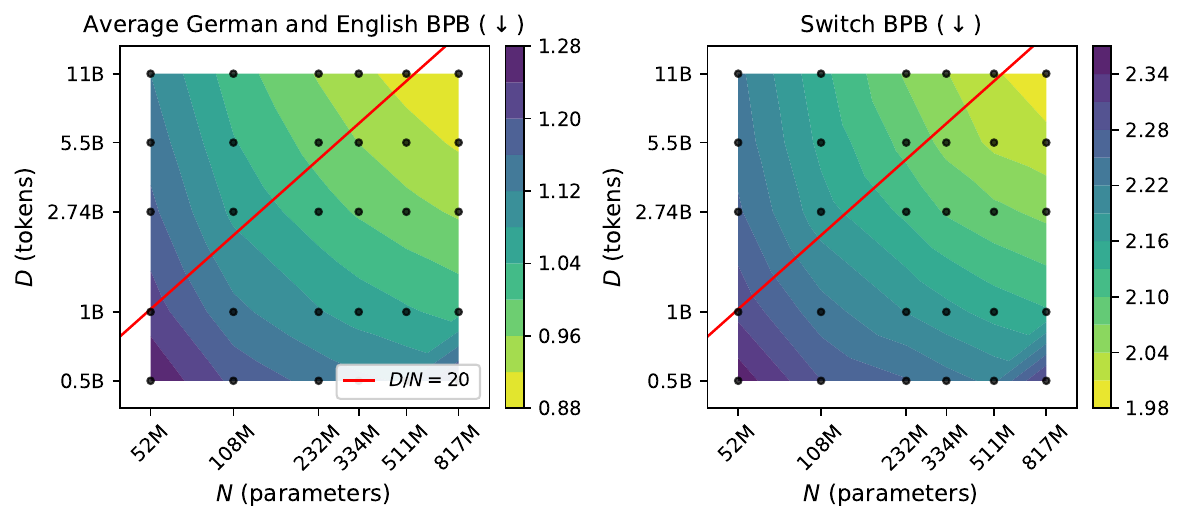}
  \caption{The $(N,D)$ landscape of Figure~\ref{fig:p1} with models trained on MonoWeb: six sizes (52M--817M) at budgets of 0.5--11B tokens (gold Denglisch eval).}
  \label{fig:p1-mw}
\end{figure*}

\begin{figure*}[p]
  \centering
  \includegraphics[width=1.0\textwidth]{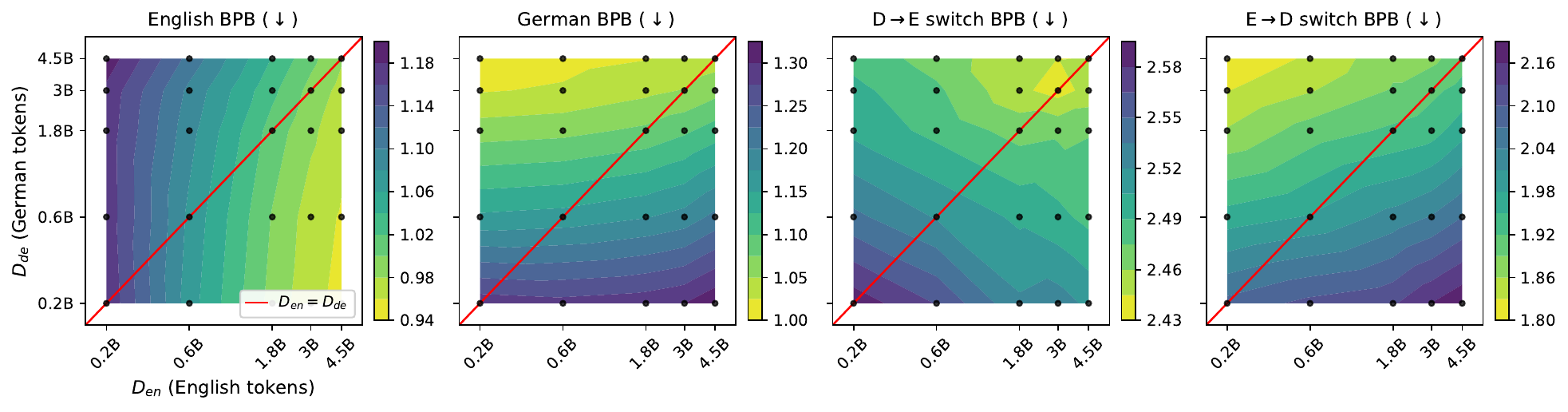}
  \caption{The language-composition grid of Figure~\ref{fig:rq3} with 137M models trained on MonoWeb over per-language budgets of 0.2--4.5B tokens; monolingual BPB is measured on held-out MonoWeb text (gold Denglisch Switch BPB).}
  \label{fig:p2-mw}
\end{figure*}

Figures~\ref{fig:p0-mw}--\ref{fig:p2-mw} keep the gold Denglisch evaluation
and instead use models trained on MonoWeb~\citep{shao-etal-2026-role} rather than our filtered FineWeb.
The MonoWeb setups differ from the main text in small ways:
The emergence ladder (Figure~\ref{fig:p0-mw}) uses the same four sizes and budget fractions.
The scaling landscape (Figure~\ref{fig:p1-mw}) covers six sizes (52M--817M) at budgets of 0.5--11B tokens instead of 0.5--52B.
The language-composition grid (Figure~\ref{fig:p2-mw}) uses a 137M model over per-language budgets of 0.2--4.5B tokens instead of 108M over 0.125--5.5B, 
with monolingual BPB measured on held-out MonoWeb text.
The code-switched data substitution experiment has no MonoWeb counterpart.
\paragraph{Discussion of TS figures:} Figure~\ref{fig:p0-ts} follows the same scaling as Figure~\ref{fig:p0}. However the TS-only model achieves much lower Switch BPB than any bilingual model in Figure~\ref{fig:p0-ts}. This is sensible,
as the code-switching specialist model is being evaluated on in-domain code-switching, which may conflate code-switching capacity with better register and style knowledge of the TongueSwitcher tweet set.

Figure~\ref{fig:p1-ts} corroborates what we know from Appendix~\ref{app:ts-fits}. 
Figure~\ref{fig:p1-ts} shows the same $(N,D)$ landscape as Figure~\ref{fig:p1}, but with Switch BPB measured on the TongueSwitcher eval set.
As in Appendix~\ref{app:ts-fits}, the additive power law still fits well: the switch floor remains far above the monolingual floor ($E{=}1.42$ vs.\ $0.50$), and data still improves Switch BPB about twice as fast as model size ($\beta/\alpha \approx 2$). Monolingual scaling saturates on this eval as well.

Figure~\ref{fig:dose-ts} shows that the effect of introducing code-switched tokens is about 3.6x more effective in-domain. Using the full 1B TS tokens lowers TS switch BPB by around 0.50 BPB at every size.

\textbf{Discussion of MonoWeb figures:} These figures can be interpreted almost exactly the same as our main-text figures. For example, Figure~\ref{fig:p0-mw} reproduces the crossing effect we saw.
This means our conclusions are not artifacts of our cleaning pipeline and the corpus we use.

\subsection{Full power-law fits on Denglisch and TongueSwitcher}
\label{app:ts-fits}

Table~\ref{tab:fits-ts} gives a complete set of power-law fits using the methodology of Appendix~\ref{app:details-rq2}.
We give the per-language monolingual fits. We also give fits for each code-switching eval set (gold Denglisch and the TongueSwitcher held-out set),
the undirected and directional switch-span fits.
The monolingual rows do not depend on the code-switching eval set.
Figure~\ref{fig:p1-ts} shows the $(N,D)$ landscape with switch-span evaluated on TongueSwitcher.

\textbf{Discussion:} The additive power law describes TongueSwitcher loss at least as well as Denglisch loss (looking at RMSE).
Our main take-aways hold when measuring code-switching ability using TongueSwitcher Switch BPB.
The irreducible floor is still roughly three times the monolingual floor ($E=1.42$ vs.\ $0.50.$).
This irreducible floor still accounts for the majority of switch loss even at our largest scale, so what remains cannot be reduced significantly with more monolingual data.
Here again the data switch BPB term decays around twice as fast as the size term ($\beta/\alpha \approx 2$), reproducing the saturation of monolingual data for switching ability.
The TongueSwitcher point estimates of the exponents are much lower in absolute terms than the Denglisch ones ($\alpha = .080$ vs.\ $.224$), but the confidence intervals
still overlap. Additionally, pinning either eval's $\alpha$ to the other's value only increases the log-RMSE by 7--18 \%.
This means that the two fitted surfaces are essentially compatible, suggesting that the exact point estimates are different to 
some degree because they sit at different places on a ridge along the optimizer of equal loss where one can trade off the floor and the exponent.
One detail that does not carry over is the ordering of the directional floors.
On Denglisch the D$\rightarrow$E floor is the higher of the two, on TongueSwitcher the E$\rightarrow$D floor is.
This is consistent with TongueSwitcher's German-matrix composition (see Table~\ref{tab:cs-corpora}).

\clearpage

\clearpage
\twocolumn[{%
\begin{center}
\small
\begin{tabular}{llccccc}
\toprule
metric (BPB) & CS eval set & $E$ & $\alpha$ (size) & $\beta$ (data) & ARE\,\% & RMSE($\log L$) \\
\midrule
German                & -- & .46 & .244 [.17,.31] & .209 [.07,.35] & 1.2 & .013 \\
English               & -- & .53 & .222 [.15,.31] & .224 [.09,.41] & 1.3 & .014 \\
German--English average & -- & .50 & .233 [.17,.31] & .217 [.07,.37] & 1.2 & .014 \\
\midrule
Switches              & Denglisch & 1.73 & .224 [.14,.34] & .412 [.15,.83] & 1.0 & .010 \\
Switches, Eng.$\rightarrow$Ger. & Denglisch & 1.61 & .286 [.17,.42] & .513 [.18,.97] & 1.2 & .012 \\
Switches, Ger.$\rightarrow$Eng. & Denglisch & 1.89 & .164 [.08,.29] & .279 [.06,.61] & 0.9 & .008 \\
\midrule
Switches              & TongueSwitcher & 1.42 & .080 [.03,.22] & .159 [.02,.55] & 0.8 & .008 \\
Switches, Eng.$\rightarrow$Ger. & TongueSwitcher & 1.36 & .127 [.04,.24] & .167 [.02,.38] & 0.8 & .009 \\
Switches, Ger.$\rightarrow$Eng. & TongueSwitcher & 1.30 & .048 [.02,.19] & .210 [.02,.61] & 0.9 & .008 \\
\bottomrule
\end{tabular}
\captionof{table}{Complete scaling fits: same models, fitting procedure, and metrics as Table~\ref{tab:fits}.
Monolingual fits are independent of the code-switching eval set.
The TS and Denglisch span exponents have overlapping CIs; pinning either eval's $\alpha$ to the other's value changes RMSE($\log L$) by only $+7\%$/$+18\%$, so the surfaces are largely compatible and the per-eval point estimates sit on a floor--exponent ridge.
The data-to-size exponent ratio $\beta/\alpha \approx 2$ is stable across both evals.}
\label{tab:fits-ts}
\vspace{1.0em}

\includegraphics[width=0.68\textwidth]{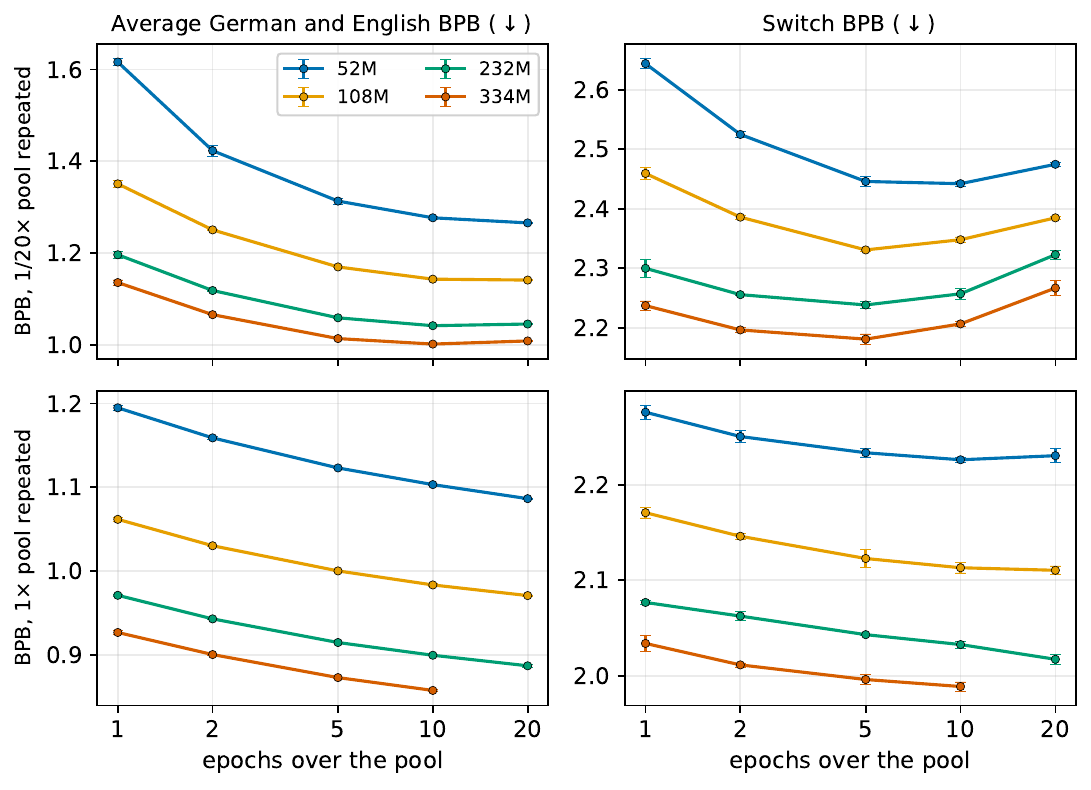}
  \captionof{figure}{Repeating scarce bilingual data trades switching ability for monolingual fluency.
  Mean $\pm$ sd over three seeds; $x$ = epochs over a fixed MonoWeb pool.
  Top row: on a $1/20\times$ Chinchilla pool, monolingual BPB keeps improving with repetition while Switch BPB is best near five epochs and degrades by twenty.
  Bottom row: with the full $1\times$ pool the trade-off disappears.
  The unfinished 334M/20-epoch cells of the bottom row are omitted.}
  \label{fig:repetition}
\end{center}
\vspace{0.4em}
}]
\section{The effect of repeating bilingual data}
\label{app:repetition}
One experiment we ran asked whether repeating bilingual data substitutes for fresh data~\citep{muennighoff-etal-2023-scaling} for switching ability.
We trained four main model sizes for $\{1,2,5,10,20\}$ epochs over two MonoWeb data pools.
One is a scarce pool containing $1/20$ of the size's Chinchilla budget, and the other is the full $1\times$ pool.
We trained three seeds per cell. Figure~\ref{fig:repetition} shows the curious result.
On the scarce pool, average monolingual BPB improves monotonically with repetition, while Switch BPB is U-shaped.
We get the best Switch BPB around five epochs and it gets clearly worse by twenty at every size.
This is best interpreted as a kind of overfitting effect specifically for switch-points while monolingual data can still be modeled better.
On the full pool this trade-off disappears and both metrics improve throughout, though we did not try repeating past 20 epochs.
Repeating scarce bilingual data thus keeps giving us monolingual fluency after it has started to cost us in switching ability.

\twocolumn[{%
\begin{center}
\includegraphics[width=0.72\textwidth]{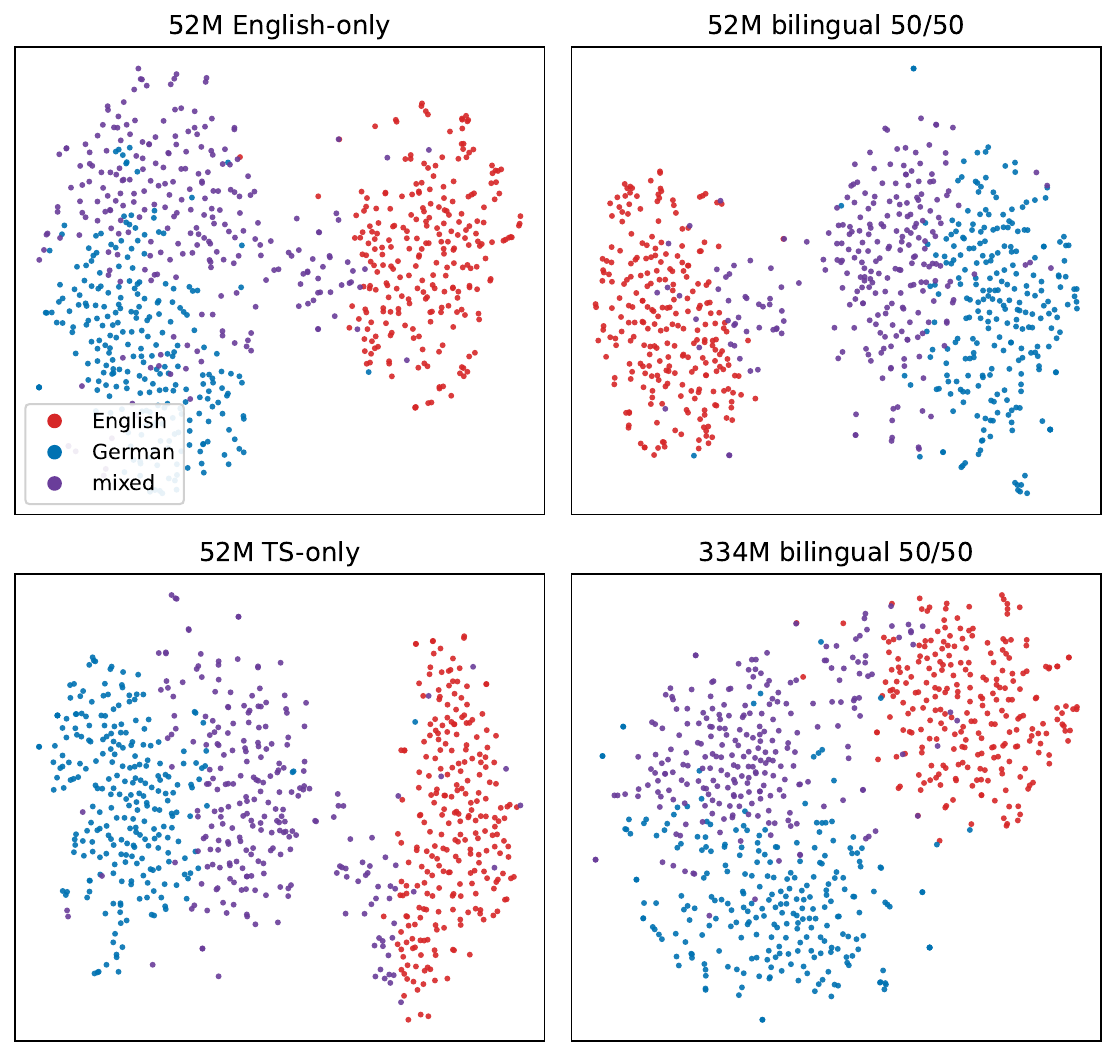}
  \captionof{figure}{t-SNE of mean-pooled final-layer representations of 250 English, 250 German, and 250 code-switched Denglisch documents (at least two language transitions each).
  First 64 tokens per document with PCA initialization and perplexity 30 at a fixed seed. Fit per panel.
  Language separation improves from English-only to bilingual to TongueSwitcher-only training; at 334M, the bilingual model starts separating the mixed documents into their own cluster, closer to the Tongueswitcher-only model.}
  \label{fig:tsne-separation}
\end{center}
\vspace{0.4em}
}]
\section{Representation-level language separation}
\label{app:representation}

We ask whether the Switch BPB gap between bilingual and code-switch-trained models at equal size (Section~\ref{sec:p3}) is because of a failure to separate the two languages internally.

We take four models: a 99.9 \% English 52M model, the bilingual 50/50 models at 52M and at 334M, and a 52M model trained only on TongueSwitcher text.
For each model we mean-pool the final-layer activations of the first 64 tokens of 250 English, 250 German, and 250 gold code-switched Denglisch documents.
We then project them with t-SNE per panel. Figure~\ref{fig:tsne-separation} shows the result.
The English-only model separates English, but German and mixed documents collapse into a single cloud.
The 52M bilingual model separates the two languages cleanly despite never seeing code-switched text,
with mixed documents sitting between the clusters.
The TongueSwitcher-only model shows the sharpest separation. We see mixed documents here forming their own cluster.
At 334M, the mixed documents separate more into their own cluster than at 52M parameters, despite the model never training on code-switched text.
This means bilingual models already separate the languages at the representation level.
So their Switch BPB gap relative to models trained on code-switched data may not be explained by an inability to distinguish the languages in activations.
We also have evidence that models learn this separation by 2 \% through training and that it exists similarly for all layers.

\end{document}